\documentclass[10pt,letterpaper]{article}
\usepackage[margin=0.80in,top=0.88in,bottom=0.90in,headheight=13pt,headsep=12pt]{geometry}
\usepackage[T1]{fontenc}
\usepackage{lmodern,times,helvet}
\usepackage{amsmath,amssymb,booktabs,graphicx,xcolor,array,multicol}
\usepackage[numbers,sort&compress]{natbib}
\definecolor{teal}{HTML}{00655F}
\definecolor{ink}{HTML}{142B42}
\definecolor{slate}{HTML}{48637C}
\definecolor{mist}{HTML}{EDF5F5}
\definecolor{accent}{HTML}{92451B}
\usepackage[colorlinks=true,allcolors=teal,bookmarksnumbered=true]{hyperref}
\newcommand{\papertitle}{Understanding Visual Representations for Attribute Alignment}
\hypersetup{pdftitle={\papertitle},pdfauthor={Ziwen Zhu and Zongwei Zhou}}
\newcommand{\lead}[1]{\par\smallskip\noindent\textbf{#1}\enspace}
\newcommand{\method}{\textsc{SP-INTER}}
\newcommand{\rawt}{Raw+$T$}
\newcommand{\orgt}{Org+$T$}
\newcommand{\unit}[1]{{\sffamily\small\bfseries\color{teal}#1}}
\newcommand{\MSE}{\operatorname{MSE}}

\newcommand{\avg}{\operatorname{mean}}
\newcommand{\best}[1]{\textcolor{teal}{\bfseries #1}}
\newcommand{\figcap}[1]{{\small\refstepcounter{figure}\noindent\textbf{Figure \thefigure.} #1\par}}
\newcommand{\tabcap}[1]{{\small\refstepcounter{table}\noindent\textbf{Table \thetable.} #1\par}\vspace{5pt}}
\newcounter{guide}
\newcommand{\guidecap}[1]{{\small\refstepcounter{guide}\noindent\textbf{Box \theguide.} #1\par}}
\makeatletter
\renewcommand{\section}{\@startsection{section}{1}{0pt}{-12pt plus -2pt minus -2pt}{5pt}{\raggedright\sffamily\bfseries\large\color{ink}}}
\renewcommand{\subsection}{\@startsection{subsection}{2}{0pt}{-9pt plus -2pt minus -2pt}{4pt}{\raggedright\sffamily\bfseries\normalsize\color{teal}}}
\def\ps@sp{\def\@oddhead{\sffamily\footnotesize\color{slate}\textbf{SP-INTER}\hfill Attribute composition and grounding}\let\@evenhead\@oddhead
\def\@oddfoot{\hfil\sffamily\small\color{slate}\thepage\hfil}\let\@evenfoot\@oddfoot}
\makeatother
\newcommand{\coderepo}{https://github.com/HenryZW/SP-INTER}
\begin{document}
\twocolumn[{\centering
{\sffamily\bfseries\color{ink}\fontsize{19.3}{22.8}\selectfont
Understanding Visual Representations\\for Attribute Alignment\par}
\vspace{9pt}
{\large Ziwen Zhu$^{1,2}$\qquad Zongwei Zhou$^{1,3}$\par}
\vspace{3pt}
{\small $^1$Johns Hopkins University \quad $^2$University of Florida \quad $^3$Johns Hopkins Medicine\par
Correspondence to Zongwei Zhou \enspace\href{mailto:zzhou82@jh.edu}{zzhou82@jh.edu}\quad\textbar\quad\href{\coderepo}{\textbf{Code on GitHub}}\par}
\vspace{12pt}
\begin{minipage}{.95\textwidth}
\unit{Abstract}\par\smallskip
\noindent A model sees objects move in some examples and rotate in others. Can it predict the effect of both changes on an object it has never seen? Moving the object changes which image patches a rotation should affect. We introduce Shared--Private Intermedia (\method), a framework for learning how attributes change the patch features of a frozen visual encoder. Each operator learns one code to edit and a second to hold fixed as context. It adds the predicted change back to the original features, giving the next operator an updated view of the object.

\smallskip\noindent
We test four pairs of changes on 120 unseen objects from an 800-object rendering benchmark. Across 3,840 trials, sequential nonlinear operators remove 43.79\% of the mean squared feature error incurred by copying the input. Adding the two average changes removes 15.91\%. In a separate segmentation study, color and pattern operators transform training examples into a visual reference for queries such as \emph{green striped sofa}. Comparing each patch with this reference raises mean mask intersection over union on held-out combinations from 60.86\% to 64.72\% with SigLIP2 and from 61.84\% to 62.73\% with DINOv2. On both encoders, our best reader keeps the original patch features and uses the prediction as a score.

\end{minipage}
\par\vspace{10pt}
\begin{minipage}{\textwidth}
\definecolor{panelbg}{HTML}{F8FAFC}
\noindent\begingroup
\setlength{\unitlength}{1pt}\setlength{\fboxsep}{0pt}%
\resizebox{\linewidth}{!}{%
\begin{picture}(1480,427)
\put(0,0){\includegraphics[width=1480pt]{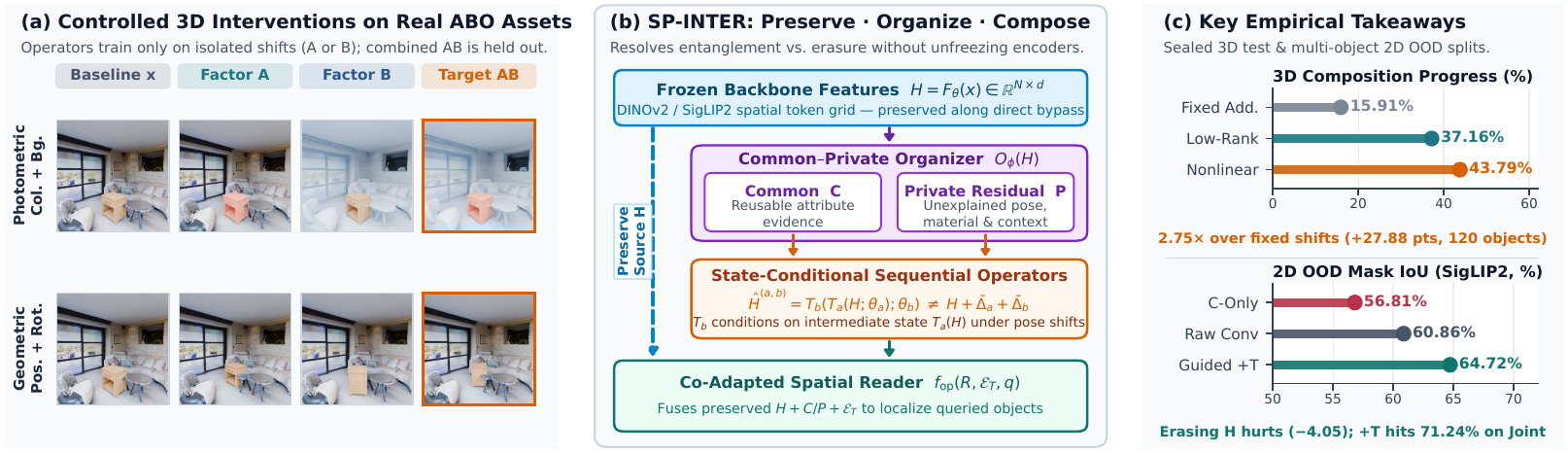}}
\put(1083,131){\colorbox{panelbg}{\makebox(106,23)[r]{\sffamily\fontsize{15.9}{18}\selectfont\color{slate}Organized}}}
\put(1081,5){\colorbox{panelbg}{\makebox(393,27){\sffamily\bfseries\fontsize{15.7}{18}\selectfont\color{teal}Guidance adds 3.86 pts overall, 5.32 on joint queries}}}
\end{picture}}\endgroup
\par\vspace{5pt}
\figcap{\label{fig:overview}\textbf{How can a model combine changes it has seen only in isolation?}
(a) The top row changes object and background color. The bottom row changes position and rotation. The operator learns from the individual edits and predicts the features of the joint target.
(b) \method{} keeps the original patch grid available as it learns to edit features.
(c) On unseen objects, nonlinear edits remove 43.79\% of the error from copying the input. In a separate grounding experiment, a predicted appearance guides the reader to the requested object. The SigLIP2 reader reaches 64.72\% mean mask IoU and 71.24\% on two-attribute queries.}
\end{minipage}

\vspace{12pt}
}]
\thispagestyle{plain}
\section{Introduction}
In Figure~\ref{fig:overview}a, moving the object changes which patches show its surface. Rotating it at its old position would now affect the background. Can a model learn these changes separately and apply both to an unfamiliar object?

The same need for context arises when a model searches for an object. In the last row of Figure~\ref{fig:audit}, a yellow striped stool and two green sofas share parts of the description \emph{green sofa with vertical stripes}. Recognizing sofas, stripes and colors separately is insufficient. The reader must determine which properties belong to the \emph{same} object.

\begin{figure*}[t]
\centering
\definecolor{pathone}{HTML}{F8FAFC}
\definecolor{pathtwo}{HTML}{FFFBF7}
\definecolor{paththree}{HTML}{F4FBF9}
\definecolor{diagramink}{HTML}{0F172A}
\begingroup
\setlength{\unitlength}{1pt}\setlength{\fboxsep}{0pt}%
\newcommand{\pathref}[2]{\colorbox{#1}{\makebox(74,24)[l]{\sffamily\bfseries\fontsize{18.6}{21}\selectfont\color{diagramink}(\S\ref*{#2})}}}
\resizebox{\linewidth}{!}{%
\begin{picture}(1530,431)
\put(0,0){\includegraphics[width=1530pt]{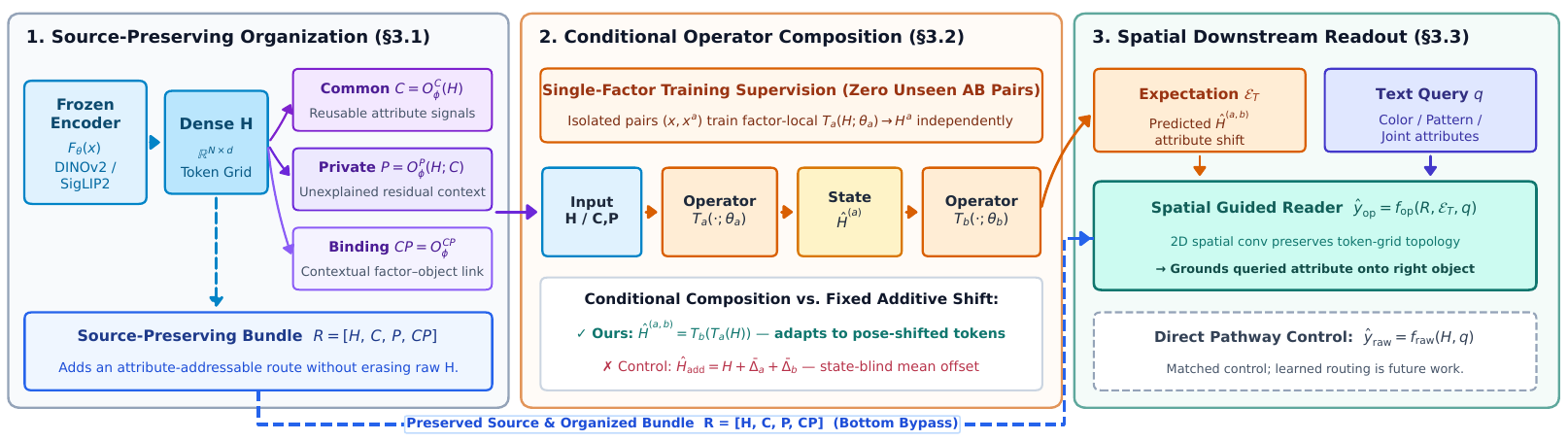}}
\put(365,383){\pathref{pathone}{sec:editable}}
\put(887,383){\pathref{pathtwo}{sec:composition}}
\put(1380,383){\pathref{paththree}{sec:readout}}
\end{picture}}\endgroup
\par\vspace{4pt}
\raggedright\figcap{\label{fig:framework}\textbf{Two uses of the same design principle.}
(1) The direct path carries the spatial grid $H$. A common code $C$ exposes features to edit, a private code $P$ retains context and $CP$ denotes their interaction ($J$ in Eq.~\eqref{eq:org}).
(2) In 3D, the second operator reads the first operator's output. Each factor learns its own codes.
(3) In 2D, separately trained color and pattern operators predict a reference $\mathcal{E}_T=e(q)$ for the query. The reader scores locations using the original grid, optionally augmented by the organized features. The 2D reader uses no 3D operator checkpoints.}
\end{figure*}

These examples pose a design problem. Reusing an attribute across objects calls for some abstraction from the instance. Locating its effect calls for retaining the very details that abstraction can obscure. A compact description of stripes, for example, gives little information about where a particular sofa ends. We therefore preserve the spatial features of a pretrained visual encoder and learn what a requested change should do to them.

\begin{table*}[t]
\tabcap{\label{tab:meaning}\textbf{What the features contribute.} The 3D predictor operates on a $16\times16$ grid. The separate 2D reader uses a $32\times32$ grid. Both grids have 192 channels per location. Each row describes information available to the model and the reason to keep it.}
\centering\small
\setlength{\tabcolsep}{4pt}
\renewcommand{\arraystretch}{1.14}
\begin{tabular*}{\linewidth}{@{\extracolsep{\fill}}>{\raggedright\arraybackslash}p{.21\linewidth}>{\raggedright\arraybackslash}p{.347\linewidth}>{\raggedright\arraybackslash}p{.382\linewidth}@{}}
\toprule
Feature & Information supplied & Why it matters\\
\midrule
\textbf{Spatial grid} $H$ & The frozen encoder's descriptor at each location in the source image. & A change may affect a small area. The direct path keeps the rest of the scene available.\\
\midrule
\textbf{Editable code} $C_a$ & A 32-channel view of each patch learned separately for each 3D factor $a$. & A common rule can edit the same coordinates across objects for this factor.\\
\textbf{Private code} $P_a$ & A second, 64-channel view of the current patch, fixed during this edit. & The effect of tint can depend on the surface already visible at that location.\\
\textbf{Support summary} $u_a$ & A 192-channel summary of four training pairs and their signed interventions. & The examples describe how this factor acts. They contain no view of the test object's edited state.\\
\midrule
\textbf{Query reference} $e(q)$ & The mean predicted appearance of four training objects after the requested 2D edits. & It gives the reader an appearance to look for without specifying where to look.\\
\textbf{Local score} $\ell_i$ & Evidence at location $i$ from a query-conditioned spatial reader. & Neighborhood evidence can link a striped patch to the outline of a sofa.\\
\bottomrule
\end{tabular*}
\end{table*}

\lead{What is shared, and what is private?}
For each 3D factor, \method{} learns two codes per patch. A common code lets the operator apply the same edit rule across objects. A private code supplies context that stays fixed during that edit. The operator returns a correction to the original grid, so the next operator sees the object in its new position.

\lead{Two uses of a prediction.}
For \emph{composition}, we ask whether training on isolated changes suffices to predict a combined change on a new object. Controlled renders of Amazon Berkeley Objects (ABO)~\citep{collins2022abo} give us the encoder output for the exact combination we request. The best sequential model removes 27.88 percentage points more error than a predictor that adds the two average shifts (Section~\ref{sec:pred}).

For \emph{grounding}, we ask whether predicting an appearance helps a reader find it. We train separate color and pattern operators on 2D composites. They turn training objects into visual references that we compare with each patch of a new scene. This use requires neither the 3D checkpoints nor the mask of the object to be found (Section~\ref{sec:grounding}).

Figure~\ref{fig:framework} shows how the two experiments use the original grid. Table~\ref{tab:meaning} summarizes the features that make these two uses possible. A third experiment asks how far a better feature prediction carries over to segmentation (Section~\ref{sec:transfer}). The distinction matters. A predictor can describe a masked object accurately even when a reader struggles to find the object in the first place.

\section{Related work}
\lead{Predicting attribute effects.}
Early work used attributes to transfer knowledge across object classes~\citep{farhadi2009describing,lampert2009learning}. The same property can look different on different objects. The red of a tomato and the red of wine are familiar examples~\citep{misra2017red}. Work on visual states and attribute prediction~\citep{isola2015discovering,pham2021learning} and attributes as operators~\citep{nagarajan2018attributes} suggests learning a transformation that can be reused across instances. Predicting a dense grid adds a spatial requirement. A high compatibility score for \emph{rotated sofa} does not specify which locations change, how far their features should move, or what a later operation should receive. A separately rendered target lets us measure all patch errors in a common coordinate system.

\lead{Evidence and access.}
Self-supervised and language-supervised encoders provide different starting points for reading a scene~\citep{oquab2024dinov2,radford2021learning,zhai2023sigmoid,tschannen2025siglip2}. Benchmarks for compositional reasoning show how a model can recognize the words in a description yet confuse their assignments~\citep{thrush2022winoground,yuksekgonul2023when,tong2024eyes}. GQA and PACO make the object or part associated with an attribute central to the task~\citep{hudson2019gqa,ramanathan2023paco}. In our scene, replacing \emph{striped stool} with \emph{striped sofa} changes the intended mask while leaving the pattern unchanged. Following the distinction between information a representation contains and information a predictor can use~\citep{xu2020theory}, we vary the reader while holding each encoder's patch grid fixed.

\lead{What a shared representation should retain.}
Work on domain separation and multimodal learning distinguishes shared features from those specific to a domain or view~\citep{bousmalis2016dsn,liang2023factorcl,wang2024decur}. Concept bottlenecks and concept embeddings expose named concepts to the predictor~\citep{koh2020concept,espinosa2022concept}. In our 3D study, the shared quantity is an edit rule across instances of a factor. The model can keep information about the current instance in a separate code and in the original grid. The split carries no guarantee of recovering independent physical causes~\citep{locatello2019challenging}.

\begin{figure*}[t]
\begin{minipage}{\textwidth}
\noindent\unit{One operator step \quad $T_a(H,\delta_a)$}\par
\vspace{4pt}
\setlength{\fboxsep}{6pt}
\noindent\colorbox{mist}{\begin{minipage}[c]{.275\linewidth}
\centering\small\textbf{Read the current patch}\\[3pt]
$C_a=E_a^c(H)$ \quad 32 channels\\
$P_a=E_a^p(H)$ \quad 64 channels\\[2pt]
$u_a$ from four training pairs
\end{minipage}}\hfill$\longrightarrow$\hfill
\colorbox{mist}{\begin{minipage}[c]{.260\linewidth}
\centering\small\textbf{Update the editable code}\\[3pt]
$C'_a=C_a+\delta_a f_a(C_a,$\\
$\phantom{C'_a=}\,P_a,u_a,\delta_a)$\\[2pt]
Keep $P_a$ fixed for this step
\end{minipage}}\hfill$\longrightarrow$\hfill
\colorbox{mist}{\begin{minipage}[c]{.295\linewidth}
\centering\small\textbf{Return to the input grid}\\[3pt]
$H+\delta_a\mu_a$\\
$+ D_a(C'_a,P_a)-D_a(C_a,P_a)$\\[2pt]
Re-encode this grid for factor $b$
\end{minipage}}
\par\vspace{5pt}
\guidecap{\label{fig:step}\textbf{A factor changes its own code, then returns an update in the original feature space.} Subtracting the two decodes cancels reconstruction error when the code stays unchanged. Different factors can use different internal coordinates because the output grid of one step has the same meaning and dimensions as the input to the next.}
\end{minipage}
\end{figure*}

\lead{Interpretation through intervention.}
Analysis by synthesis evaluates an internal hypothesis by comparing its consequences with observations~\citep{yuille2006vision,kulkarni2015picture}. Here the hypothesis is that a learned transformation implements a particular edit. We can vary the requested amount, compose it with a second edit and compare the predicted features with a new observation. A failure can therefore be localized to an intervention and a setting even when individual feature coordinates have no obvious names.

\section{Learning to compose changes}
\label{sec:pred}
\subsection{What the operator sees}
Let $H=F(x)\in\mathbb{R}^{N\times d}$ be a grid of patch features from a frozen encoder. For an intervention on factor $a$ of signed size $\delta_a$, let $H^a=F(x^a)$ be the features of the new render. During training, each pair shows a single change. At test time the model receives $H$, the two requested changes and examples from training objects. The two single-change renders and the joint target $H^{ab}$ are withheld from the predictor.

We use DINOv2-L/14~\citep{oquab2024dinov2} at the native $672\times672$ resolution. The patch grid keeps information about \emph{where} a change occurs. We take four depths to include features from earlier and later stages of the encoder, then pool and project them to $16\times16$ locations with 192 channels each (Appendix~\ref{app:details}). Pooling bounds the number of locations we store for each view. Projecting all depths to the same width lets us average their features instead of storing four full maps. A fixed projection also gives every method the same prediction target. We treat these dimensions as computational choices and do not claim they are optimal.

\lead{Why keep a grid?}
A pooled descriptor can dilute the evidence from a small object. More importantly, two feature maps that differ only by a permutation of their locations have the same mean. A predictor of that mean could therefore miss an entire displacement. Our target preserves the patch indices, so predicting the right surface at the wrong location incurs error. We still use pooling for information that should apply to every patch, such as the summary of a training intervention.

\subsection{Start with the mean change}
A useful control should know both the direction and the amount of the requested change. We estimate a mean change per unit intervention from the training pairs $\mathcal D_a$,
\begin{equation}
\mu_a=\frac{1}{|\mathcal D_a|}\sum_{i\in\mathcal D_a}
\frac{H_i^a-H_i}{\delta_{a,i}}.
\label{eq:mean}
\end{equation}
Each $\mu_a$ is an entire patch grid. It can encode, for instance, a tendency for features near the top of the image to change when an object moves up. The additive prediction
\begin{equation}
\widehat H_{\rm add}^{ab}=H+\delta_a\mu_a+\delta_b\mu_b
\label{eq:add}
\end{equation}
scales both grids by the requested amounts. The offsets depend on location and magnitude, but their values for a given request are identical across objects. This is the restriction we relax.

\begin{table*}[t]
\tabcap{\label{tab:3d}\textbf{Composing changes on new objects.} Percentage of feature error removed relative to copying the input. Each test pairing has 960 cases. The last two columns pool all 3,840 cases in each split and show mean $\pm$ sample standard deviation over three training seeds. The order follows the column headings.}
\centering\small
\setlength{\tabcolsep}{4pt}
\begin{tabular*}{\linewidth}{@{\extracolsep{\fill}}lrrrrrr@{}}
\toprule
&\multicolumn{4}{c}{Test pairing, first change followed by second}&\multicolumn{2}{c}{Pooled progress}\\
\cmidrule(lr){2-5}\cmidrule(l){6-7}
Predictor & Tint + background & Tint + light & Horiz. + background & Vertical + rotation & Validation & Test \\
\midrule
Addition &21.18&9.27&17.92&11.92&$15.67\pm0.01$&$15.91\pm0.01$\\
Low rank &\best{47.61}&19.09&43.39&26.89&$37.52\pm5.81$&$37.16\pm5.91$\\
Nonlinear &47.39&\best{23.41}&\best{46.78}&\best{40.41}&$44.13\pm0.28$&$\mathbf{43.79}\pm0.28$\\
\bottomrule
\end{tabular*}
\end{table*}

\begin{figure*}[t]
\centering\includegraphics[width=\linewidth]{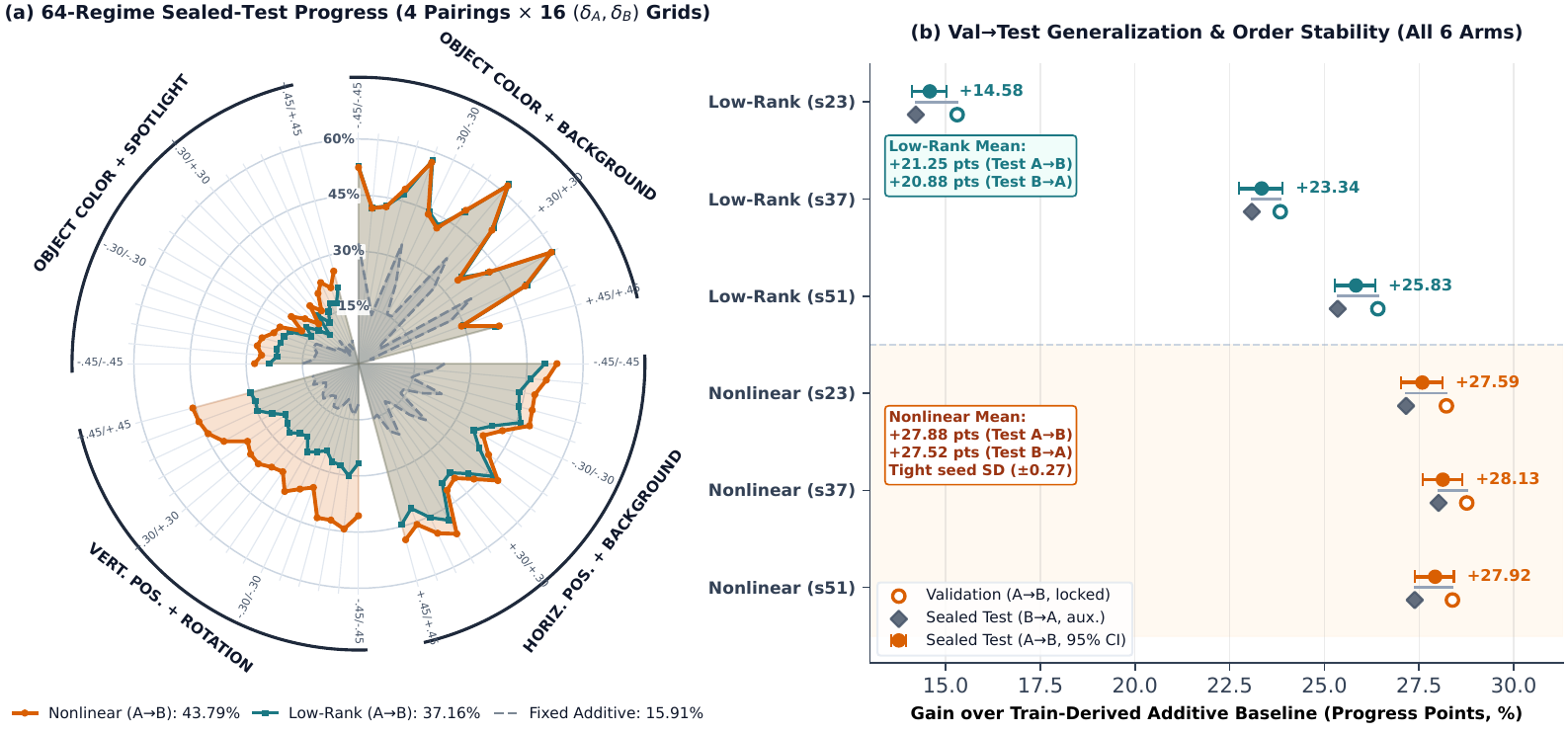}\par\vspace{4pt}
\raggedright\figcap{\label{fig:landscape}\textbf{Conditional edits improve on addition across all 64 settings when averaged over seeds.}
(a) Radius gives the fraction of copy error removed in each group of test cases. Each quadrant pairs two factors at 16 combinations of signed inputs. The largest separation between learned families occurs for vertical motion and rotation.
(b) Each row shows a single training run. Gains are relative to addition. Open circles show validation, filled circles show the test result in the selected order and diamonds reverse that order. Bars give 95\% intervals from resampling test objects.}
\end{figure*}

\subsection{Learn the part that depends on the image}\label{sec:editable}
For each factor we learn two token-wise encoders and a decoder (Box~\ref{fig:step}). The \emph{common code} $C_a$ is editable. Training asks the same update rule to work across objects, so it has an incentive to expose information useful for the requested change. The \emph{private code} $P_a$ supplies instance context. For example, the visible surface of a chair might affect the response to a tint. We allow the update to read $P_a$ without requiring it to predict that context anew. Separate branches compute both codes from $H$ and train jointly. Neither has a prescribed semantic interpretation.

A third input, $u_a$, describes the intervention using four single-change training pairs. For each pair, we average the tokens before and after the change and concatenate the two means, their difference, and the signed change. A set encoder pools these examples into one vector. Using a set makes the result insensitive to the arbitrary order of the supports. This shared context describes the change, while $C_a$ and $P_a$ describe the current patch.

We write the code update and the resulting correction to the additive estimate as
\begin{align}
 C'_a &= C_a+\delta_a f_a(C_a,P_a,u_a,\delta_a),\label{eq:change}\\
 T_a(H,\delta_a)&=H+\delta_a\mu_a \nonumber\\
 &\quad +D_a(C'_a,P_a)-D_a(C_a,P_a).
 \label{eq:teacher}
\end{align}
The decoder receives the same private code on both paths. The direct $H$ term preserves the input even if decoding from the two codes is imperfect. At initialization the learned correction is zero, so the teacher starts at its additive control. For $\delta_a=0$ the output equals $H$ exactly.

We compare a rank-12 gated update with a nonlinear network of hidden width 64. Both are conditional. The low-rank model restricts how $C_a$ enters the update, whereas the nonlinear model mixes $C_a$ with the other inputs before its nonlinearity. Training minimizes feature prediction error with auxiliary losses for reconstruction, transfer of the changed code and stability of the private code (Appendix~\ref{app:loss}).

\subsection{Testing composition}\label{sec:composition}
For the order $a$ then $b$, we compute
\begin{equation}
\widehat H^{ab}=T_b\bigl(T_a(H,\delta_a),\delta_b\bigr).
\end{equation}
The second operator computes its own codes on the first prediction. This gives it access to the changed state. To see what changes after the first step, write $r_b(H)=T_b(H,\delta_b)-H$. The difference between sequential prediction and computing both learned updates on the initial state is
\begin{equation}
r_b\big(T_a(H,\delta_a)\big)-r_b(H).
\label{eq:response}
\end{equation}
For the additive predictor this term is identically zero. A conditional operator can change its response at a patch where the first edit has replaced background with part of an object. The model does not explicitly move tokens between patches. Its inputs include contextualized backbone features and a location-dependent mean change.

\lead{Controlled renders.}
We split 800 ABO assets into 560 training, 120 validation and 120 test identities. For each camera setting we render the source, six single changes and four combined changes with Blender Cycles. The 95,040 renders include combined training images, which the teacher loss and checkpoint selection exclude. For each family and seed we select a single order using combined validation examples and evaluate that order on the test identities. All six runs select the order shown in Table~\ref{tab:3d}.

\lead{How much error is removed?}
Copying the input is a strong reference when a change affects only a few patches. We pool squared errors across cases and define progress relative to that prediction as
\begin{equation}
G=100\left(1-\frac{\sum_i\MSE(\widehat H_i^{ab},H_i^{ab})}
{\sum_i\MSE(H_i,H_i^{ab})}\right).
\label{eq:progress}
\end{equation}
Copying $H$ scores zero and exact prediction scores 100. A negative score means the prediction increased the error. Pooling gives greater influence to cases where the intervention changed the features more. Averaging the four pairing scores need not recover the pooled score.

\subsection{The largest gap is in position and rotation}
On previously unseen objects, the nonlinear operator removes 43.79\% of the error of copying the source, compared with 15.91\% for addition and 37.16\% for the low-rank model (Table~\ref{tab:3d}). The low-rank model varies more across training seeds. Every learned model improves on addition, with a positive lower bound for each within-seed object bootstrap interval (Table~\ref{tab:seeds}).

\lead{Which changes are difficult?}
Changing the object tint and changing the background have effects in largely separate regions. The two learned families differ by just 0.22 points on this pair. When we change the spotlight instead, the material tint and the light both affect the same surface. Even the nonlinear operator removes only 23.41\% of the copy error here, compared with 47.39\% for tint and background. The contrast suggests a difficulty with coupled appearance changes. Shading and material effects vary together in these renders, so their contributions remain unresolved.

\lead{Where does the training seed matter?}
Vertical displacement followed by rotation produces the largest mean gap between the learned families, 13.52 points. The same pair also reveals the most uneven performance (Figure~\ref{fig:stability}). The low-rank model gains just 1.29 points over addition at seed 23 and 24.04 points at seed 51. Across these three fits, the nonlinear gain remains between 28.36 and 28.68 points. Here both the mean and the variation favor the nonlinear model, although its parameter count also differs.

\lead{Do a few large edits explain the result?}
Figure~\ref{fig:landscape}a groups test trials by the factor pair and both signed input values. This gives 64 groups of 41 to 79 trials. Within each group we recompute Eq.~\eqref{eq:progress} before comparing methods. Both families beat addition in all 64 groups when averaged across seeds. Across individual fits, the nonlinear model wins 192 of 192 comparisons and the low-rank model wins 190. Both exceptions occur at seed 23 for vertical displacement $+0.45$ followed by rotation $+0.30$ or $+0.45$. The groups share objects, so the counts describe coverage rather than independent statistical tests.

\lead{Does order matter?}
As Figure~\ref{fig:landscape}b shows, reversing the order yields 36.79\% for the low-rank model and 43.43\% for the nonlinear model. The small mean differences of 0.37 and 0.36 points show that the mean advantage of the selected order is modest. The comparison with addition tests the complete learned operator. To isolate the role of the updated state in Eq.~\eqref{eq:response}, one would also need to predict both learned changes from the original state and add them.

\begin{figure*}[t]
\begin{minipage}{\textwidth}
\unit{How the guided reader looks for a green sofa with vertical stripes}\par\vspace{5pt}
\setlength{\fboxsep}{7pt}
\noindent\colorbox{mist}{\begin{minipage}[t]{.45\linewidth}
\small\textbf{Before inference \enspace What should it look like?}\par\smallskip
Choose four training sofas with known masks. Apply the green and vertical-stripe edits in both orders. Pool inside each sofa and average the results.\par\smallskip
\textcolor{teal}{\textbf{One reference}} \quad $e(q)\in\mathbb{R}^{192}$
\end{minipage}}\hfill
\colorbox{mist}{\begin{minipage}[t]{.45\linewidth}
\small\textbf{At inference \enspace Where could it be?}\par\smallskip
Encode the whole scene. Use the query to weight feature channels and use neighboring patches to score each location. No sofa mask is given.\par\smallskip
\textcolor{teal}{\textbf{One grid}} \quad $X\in\mathbb{R}^{32\times32\times192}$
\end{minipage}}
\par\vspace{5pt}
\noindent\hfil{\small\textbf{At each location}\quad spatial score $+$ scaled similarity to the reference $\longrightarrow$ mask logit}\hfil\par
\vspace{2pt}
\guidecap{\label{fig:reader}\textbf{Training masks provide appearance, while the test image provides location.} Pooling removes the explicit layout of the training patches from the reference. The spatial reader keeps the location of every patch, so two sofas can receive different scores for the same query.}
\end{minipage}
\end{figure*}

\section{Finding the object that fits a query}
\label{sec:grounding}
The preceding experiment asks what an object would look like after a known change. A segmentation system faces a different question. Given a description and an image, which pixels belong to matching objects? A transformation can help without ever editing the test image. We use it to construct examples of the requested appearance from training objects, then compare those examples with the scene.

\subsection{Scenes, queries and held-out combinations}
We build $672\times672$ scenes by compositing cutouts of rendered ABO objects. We recolor them and apply controlled patterns, varying scale, placement and distractors. The cutout library draws on 560 3D training identities and 100 validation identities after screening near duplicates. The 3D test identities remain separate. The vocabulary includes six colors and six patterns. Eleven categories have training supports, with an additional unused category label.

Each scene gives three segmentation queries (Task C). A query names a category together with a color, a pattern or both. Its target is the union of the visible masks of matching instances. For example, \emph{green sofa} can select two sofas, while \emph{green sofa with vertical stripes} may select only one. No target mask or instance identifier is supplied for Task C. Two auxiliary tasks use supplied regions. Task A names one region's color or pattern. Task B predicts the attribute two regions share, with an additional class for no match.

We train on 3,000 scenes. A further 400 scenes use familiar identities in new arrangements. All three out-of-distribution (OOD) tests use unfamiliar identities. They withhold a color--pattern pairing (400 scenes), a category--color pairing (200) or a category--pattern pairing (200) on the designated object. The evaluation thus comprises 1,200 familiar-identity and 2,400 OOD queries. Only the first OOD split withholds color--pattern pairs. \emph{Joint} describes a query that specifies two attributes, regardless of split.

\begin{table*}[t]
\tabcap{\label{tab:readers}\textbf{Segmentation on ABO composites.} Native mask IoU in percent, averaged over three reader seeds. All OOD scenes contain new identities. Columns under \emph{Held-out pairing} give the additional constraint on the designated object. Columns under \emph{Query} average each query type across these three splits. Macro gives all nine cells equal weight. The final column reports mean $\pm$ sample SD.}
\centering\small\setlength{\tabcolsep}{3.5pt}
\begin{tabular*}{\linewidth}{@{\extracolsep{\fill}}llrrrrrrrr@{}}
\toprule
&&&\multicolumn{3}{c}{Held-out pairing}&\multicolumn{3}{c}{Query}&\\
\cmidrule(lr){4-6}\cmidrule(lr){7-9}
Encoder & Reader & Seen & Color--pat. & Cat.--color & Cat.--pat. & Color & Pattern & Joint & Macro OOD\\
\midrule
DINOv2 & Pointwise &54.38&50.35&54.82&51.03&58.20&41.62&56.38&$52.07\pm1.25$\\
 & Raw &66.39&61.08&62.23&62.22&62.89&54.50&68.14&$61.84\pm0.72$\\
 & Capacity &63.56&58.78&59.98&59.81&60.30&52.58&65.69&$59.52\pm0.59$\\
 & Organized &59.72&54.06&56.24&54.87&56.66&48.34&60.17&$55.06\pm0.79$\\
 & \best{Raw+$T$} &66.34&61.50&64.00&62.67&62.99&55.42&\best{69.77}&$\mathbf{62.73}\pm0.64$\\
 & \orgt{} &65.91&60.68&62.19&62.47&59.15&56.91&69.28&$61.78\pm3.35$\\
\midrule
SigLIP2 & Pointwise &46.55&44.48&47.51&45.14&47.39&42.28&47.47&$45.71\pm1.21$\\
 & Raw &64.03&61.05&60.64&60.90&58.56&58.09&65.93&$60.86\pm0.71$\\
 & Capacity &64.32&60.13&61.08&60.87&58.15&58.30&65.62&$60.69\pm1.88$\\
 & Organized &60.02&56.63&56.19&57.61&52.83&55.15&62.44&$56.81\pm1.72$\\
 & \best{Raw+$T$} &68.50&64.56&64.73&64.87&62.99&59.93&\best{71.24}&$\mathbf{64.72}\pm2.14$\\
 & \orgt{} &68.74&63.44&63.47&64.46&60.58&59.73&71.05&$63.79\pm0.06$\\
\bottomrule
\end{tabular*}
\end{table*}

\begin{figure*}[t]
\centering\includegraphics[width=\linewidth]{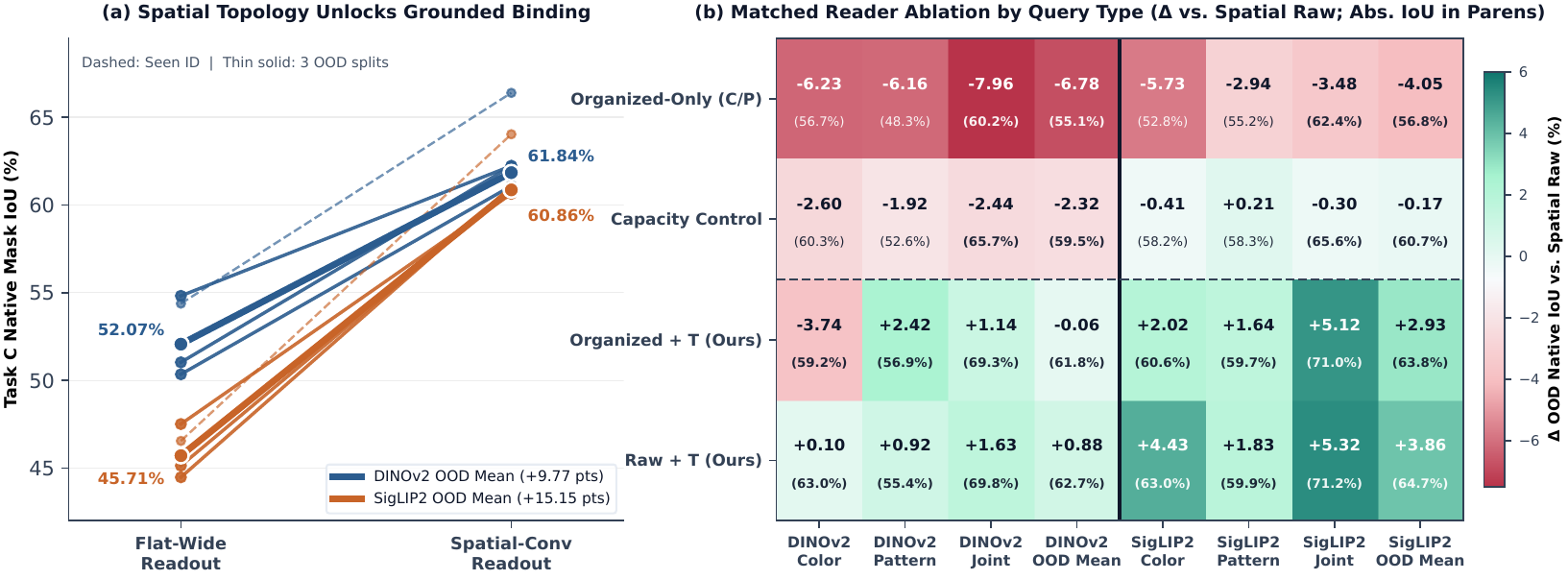}\par\vspace{4pt}
\raggedright\figcap{\label{fig:comparison}\textbf{The spatial reader delivers the largest gain. Guidance adds most on joint SigLIP2 queries.}
(a) Thin lines compare pointwise (Flat-Wide) and spatial readers within each split. Thick lines connect their OOD means. The legend subtracts the displayed means.
(b) Each cell gives the change in mask IoU from the raw spatial reader in percentage points, with absolute IoU below. Organized-Only uses the residual in Eq.~\eqref{eq:org} without guidance. It retains $H$. Both guided readers use the same reference bank for a given encoder.}
\end{figure*}

\subsection{Constructing a reference for each query}
The reference summarizes appearance while the scene grid retains location (Box~\ref{fig:reader}). We build the two representations separately because the positions of the training objects give no reliable cue to the target's position in a new scene.

\lead{Learn an isolated edit.}
We train one operator for color and another for pattern on pairs of training scenes that differ in one attribute of a selected object. With $h_i$ the feature of patch $i$, $m_i$ its mask weight and $\bar h_m$ the object's masked mean, the operator has the form
\begin{equation}
h'_i=h_i+m_i\,g(h_i,\bar h_m,e_s,e_t).
\label{eq:2d}
\end{equation}
The vectors $e_s,e_t$ encode the source and requested attribute values. The patch feature describes local appearance, the mean supplies object context and the mask confines the update to the selected object. The target is the frozen feature grid of the edited image. We use the operator without an extra code decomposition for both guided reader variants.

\lead{Turn training objects into references.}
For each active category we select four distinct training objects, 44 in total. To form the reference for a green striped sofa, we apply the color and pattern operators to each support sofa. We average the two orders, pool within each sofa's mask and average the resulting vectors across supports. For one attribute we use just the corresponding edit. This gives one vector $e(q)$ for each supported query $q$. These vectors can be computed before the test scene is available. All reader seeds for a given encoder use the same frozen set of vectors from teacher seed 23.

\subsection{Where the reference enters the reader}\label{sec:readout}
We use separate $32\times32$ grids of 192-dimensional features from frozen DINOv2-L and SigLIP2-B encoders. The denser grid retains more locations for small objects. The query combines learned category, attribute and query-type embeddings with a projection of fixed SigLIP2 text features. The learned embeddings identify the exact labels in our vocabulary. The text vectors supply relationships between their names learned outside the benchmark. Readers for both visual encoders receive the same text vectors.

The raw spatial reader projects each patch to 256 channels. The query modulates channel scales and biases. Three $3\times3$ convolutions let a patch that shows only stripes draw on nearby evidence of a sofa. A $1\times1$ convolution predicts a mask logit $\ell_i$. We compare this with a wide pointwise reader that scores each patch independently after encoding.

For a guided reader, let $x_i$ denote the feature entering the reader. We add one similarity score to each mask logit,
\begin{equation}
\ell'_i=\ell_i+6\gamma\cos(Wx_i+b,e(q)).
\label{eq:cos}
\end{equation}
The learned projection aligns a patch with the space of expected appearances. A scalar $\gamma$ controls the influence of the comparison. A high score at one patch can support a local prediction without requiring every patch of the object to resemble its average. The teachers and reference vectors stay fixed during reader training. The reader, projection and gain learn together.

\lead{Why compare patches instead of averaging the scene?}
The input to Task~C contains no target mask. A single score for the whole scene could reward an image containing a green object and a striped object in different places. Scoring every location lets a reference favor one sofa over another. For the two region tasks, we already know where to look. Task~A compares a masked mean of normalized projected features with a global reference for each candidate color or pattern. Task~B scores each candidate in both supplied regions and takes the smaller similarity, so strong evidence on only one object is insufficient. The no-match logit receives no reference increment.

\lead{What the organized variant changes.}
In the raw reader $X=H$. The organized variant adds a learned residual according to
\begin{align}
 C &= g_c(H),\qquad P=g_p(H-LC),\nonumber\\
 J &= g_j([C,P,\avg_i C_i]),\nonumber\\
 X &= H+B\bigl(Q[H,C,P,J]\bigr).
\label{eq:org}
\end{align}
Here $C$ receives attribute supervision. The projection $L$ estimates what $C$ can explain, so $P$ can encode the residual. The interaction features $J$ combine local evidence with a broadcast scene mean. $Q$ mixes the channels and $B$ maps them back to width 192. Initializing $B$ to zero makes the starting input exactly $H$. Unlike the factor-specific 3D operator, this organizer is shared across tasks and learns with the reader. Both organized variants retain the original grid. In particular, the 3D private code in Box~\ref{fig:step} is computed from the entire patch, whereas this 2D private code is computed from a residual. We distinguish them because they serve different purposes. One conditions a single intervention and the other helps a reader combine evidence across tasks.

\lead{Reading the comparison.} In Table~\ref{tab:readers}, $+T$ denotes the reference score in Eq.~\eqref{eq:cos}. \rawt{} scores the original grid, and \orgt{} scores the grid with the learned residual. We keep the reference table fixed between them. The \emph{Capacity} reader replaces the organizer with a residual multilayer network and receives no reference score.

\subsection{The spatial reader gives the largest gain}
Figure~\ref{fig:comparison} separates the choice of reader from the use of guidance. Replacing the pointwise reader with the raw spatial reader improves macro OOD IoU by 9.78 points on DINOv2 and 15.15 points on SigLIP2 using unrounded means. This change also increases parameter count and changes how the query enters the model. The comparison measures the entire reader design.

\lead{Guidance helps on both encoders.}
On SigLIP2, adding the reference score to the raw spatial reader raises macro IoU from 60.86\% to 64.72\%. The improvement is largest for joint queries, from 65.93\% to 71.24\% (+5.32 points using unrounded scores). Within the 400 joint queries that specifically withhold a color--pattern pair, the corresponding scores are 64.94\% and 69.67\%. On DINOv2, the macro gain is smaller (+0.88 points) and the joint gain is 1.63 points. The macro differences are positive for each of the three reader seeds on both encoders. They reflect variability in reader fitting with a fixed teacher.

\lead{Which queries benefit?}
Figure~\ref{fig:queryeffects} separates the type of query from the combination missing in training. The SigLIP2 joint gain exceeds 4.7 points in every split. Its largest individual gain, 6.27 points, occurs for color alone when the category--color assignment is new. DINOv2 gains at most 0.16 points on color alone. Even the same type of query can therefore respond quite differently to guidance.

A mean gain can conceal losses on individual images. We pair each guided mask with its unguided counterpart for the same query, split and seed. Averaging the fraction of strict IoU improvements equally across the three OOD splits and three fits gives 61.38\% for SigLIP2 and 50.78\% for DINOv2. The remainder includes ties. These repeated comparisons use the same scenes and teacher bank.

\begin{figure*}[t]
\centering\includegraphics[width=\linewidth]{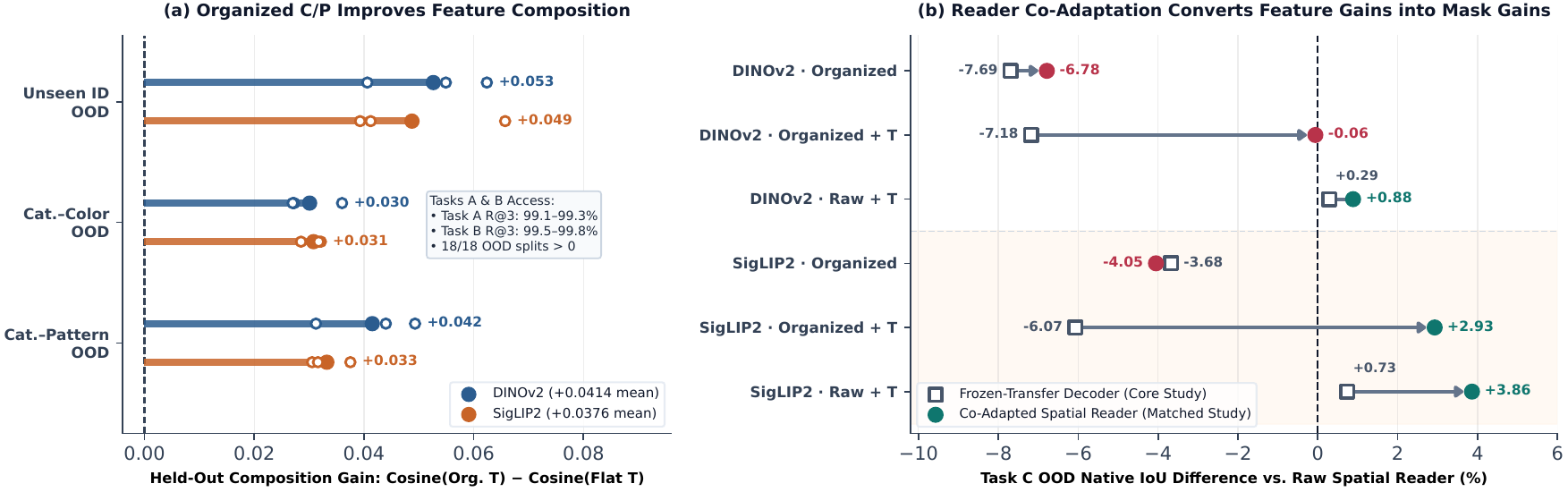}\par\vspace{4pt}
\raggedright\figcap{\label{fig:bridge}\textbf{A better prediction of the object feature need not yield a better mask.}
(a) The organized predictor improves cosine similarity over the flat learned predictor in all 18 comparisons. Open circles show individual fits and filled circles show their means. Unseen ID OOD denotes the color--pattern holdout.
(b) Squares show transfer from a frozen predictor. Circles show the separate spatial reader experiment with jointly learned scoring components. Both train a decoder. The arrows compare protocols that differ in several respects, so they cannot isolate the effect of adapting one component.}
\end{figure*}

\lead{Does the reader need an organizer?}
The best mean on both encoders comes from \rawt{}. Adding guidance to the organized reader also improves its performance, by 6.72 points on DINOv2 and 6.98 points on SigLIP2. The organized reader alone trails the raw reader even though both have access to $H$. This comparison cannot establish the cost of removing $H$. The capacity control also trails the raw reader. Extra parameters in that form do not reproduce the gain from the reference score.

The best average also hides a reversal. For DINOv2 pattern queries, \orgt{} reaches 56.91\%, compared with 55.42\% for \rawt{}. For color, it falls from 62.99\% to 59.15\%. These differences motivate testing whether the choice of reader should depend on the query. Choosing the winner after observing test scores would overstate what such a system could achieve.

\section{When does prediction help?}
\label{sec:transfer}
\subsection{Predicting pooled features from labels}
The reference score in Eq.~\eqref{eq:cos} depends on both an expected appearance and a learned comparison. To study feature prediction separately, we run a different experiment. From a category, color and pattern, a predictor estimates the average frozen feature inside the corresponding object's mask. It receives training-set averages for each label and learned label embeddings. The target mask is used to construct training and evaluation targets. No query-image feature enters the predictor.

The flat predictor uses 192-dimensional label averages. The organized predictor uses a separate organizer with color and pattern codes, a private code and a context-dependent interaction, for 448 channels total. Both predict the same 192-dimensional raw feature. A simple control sums the three raw label averages and subtracts twice the overall training mean. This centers each label effect on the same reference. It is a different control from the spatial displacement in Eq.~\eqref{eq:add}.

\begin{table}[t]
\tabcap{\label{tab:cos}\textbf{Predicting an object's mean feature.} OOD cosine similarity on joint queries. Higher is better. All predictors use the same training examples.}
\centering\small
\begin{tabular*}{\linewidth}{@{\extracolsep{\fill}}lrr@{}}
\toprule
Input and predictor & DINOv2 & SigLIP2\\\midrule
Flat, learned & 0.7832 & 0.7803\\
Organized, learned & 0.8246 & 0.8179\\
Raw label means, additive & \best{0.8423} & \best{0.8373}\\
\bottomrule
\end{tabular*}
\end{table}

\begin{table}[t]
\tabcap{\label{tab:transfer}\textbf{Transfer from a frozen feature predictor.} OOD Recall@3 for the two region tasks and mask IoU for the segmentation task, all in percent. Column C includes the sample standard deviation across three training seeds. Raw is the reference from the main reader experiment. The rows with predictors use the separately trained pooled-feature model. Its scores enter Task C only.}
\centering\footnotesize\setlength{\tabcolsep}{2pt}
\begin{tabular*}{\linewidth}{@{\extracolsep{\fill}}llrrr@{}}
\toprule
Encoder&Input & A & B & C\\\midrule
DINOv2&Raw &98.42&99.56&$61.84\pm0.72$\\
&Raw + predictor&98.81&99.69&$62.13\pm2.30$\\
&Organized&99.32&99.64&$54.15\pm3.29$\\
&Org. + predictor&99.07&99.76&$54.66\pm2.43$\\\midrule
SigLIP2&Raw &98.49&99.65&$60.86\pm0.71$\\
&Raw + predictor&98.79&99.77&$61.59\pm0.72$\\
&Organized&99.00&99.51&$57.18\pm2.70$\\
&Org. + predictor&99.14&99.74&$54.79\pm5.13$\\
\bottomrule
\end{tabular*}
\end{table}

\begin{table*}[t]
\tabcap{\label{tab:external}\textbf{Segmentation with different training budgets.} Mean native mask IoU (\%). The first three systems use pretrained weights directly. The last two use target supervision. For CLIPSeg only the segmentation decoder is updated.}
\centering\small
\begin{tabular*}{\linewidth}{@{\extracolsep{\fill}}llrrrr@{}}
\toprule
System & Target training & Color & Pattern & Joint & Macro OOD\\\midrule
CLIPSeg~\citep{luddecke2022clipseg}&None&52.80&36.26&51.19&46.75\\
Grounding DINO + SAM 2~\citep{liu2024groundingdino,ravi2025sam2}&None&56.47&47.79&46.84&50.37\\
Florence-2~\citep{xiao2024florence2}&None&62.17&52.46&69.15&61.26\\
\midrule
SigLIP2 \rawt{} & Paired teachers and reader &62.99&59.93&71.24&$64.72\pm2.14$\\
CLIPSeg & Decoder only &71.22&66.40&75.86&$71.16\pm0.24$\\
\bottomrule
\end{tabular*}
\end{table*}

\begin{figure*}[t]
\centering\includegraphics[width=\linewidth]{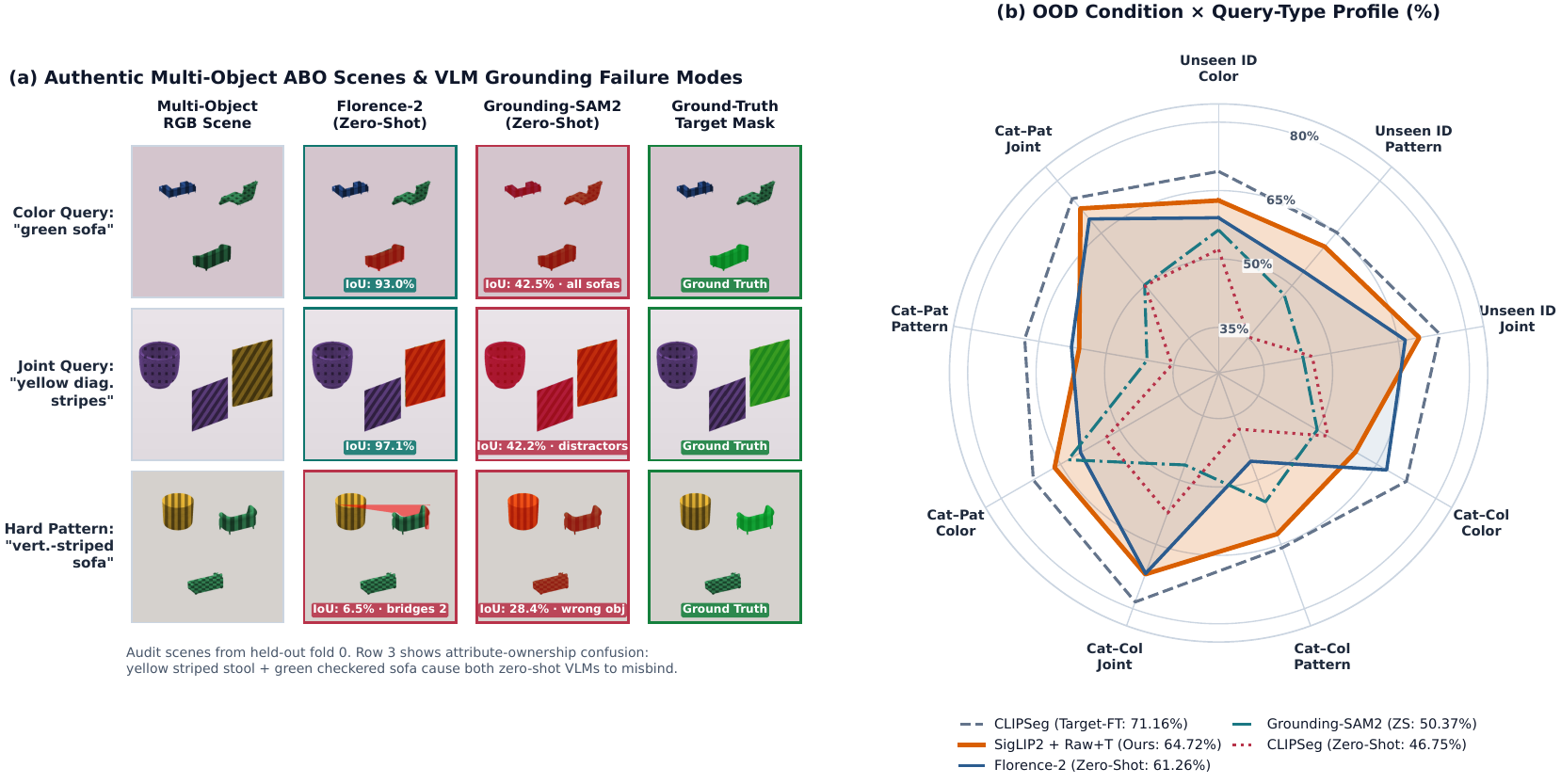}\par\vspace{4pt}
\raggedright\figcap{\label{fig:audit}\textbf{Finding an object when several candidates share an attribute.}
(a) Red overlays show predictions and green overlays show targets in a training-fold audit. In the last row, Florence-2 connects the striped stool to the target sofa. Grounding DINO with SAM~2 selects the other sofa.
(b) Each spoke gives mask IoU for one query type on one OOD split. Unseen ID, Cat-Col and Cat-Pat respectively withhold color--pattern, category--color and category--pattern pairs. All three use new identities. Target-FT trains only the CLIPSeg decoder. The examples at left are outside these evaluation splits.}
\end{figure*}

Organized inputs improve cosine similarity over the flat learned predictor in all 18 backbone--seed--condition comparisons. The mean gains are 0.0414 for DINOv2 and 0.0376 for SigLIP2 (Figure~\ref{fig:bridge}a and Table~\ref{tab:cos}). However, the additive control has the highest mean cosine on both backbones. Averaging features within a mask removes the need to infer where the object is. The relative performance of addition on this task and on whole-grid prediction cautions against treating these tests as interchangeable.

\subsection{Transferring a frozen predictor}
We freeze the learned predictor and its organizer, where present, and train a new spatial reader. In this experiment, the cosine is taken against the original patch features without the learned projection in Eq.~\eqref{eq:cos}. Its gain is trainable and applies only to segmentation. The organized reader also learns a residual projection from frozen organized features. The decoder is trained in every condition.

Table~\ref{tab:transfer} illustrates the difference between recognizing a property \emph{inside a supplied region} and finding that region. For Task A, success means the correct attribute appears among the top three of six labels. For Task B, there are seven choices including no match. Scores near the ceiling leave little room to distinguish readers. The organized SigLIP2 reader with a frozen predictor obtains 99.14\% and 99.74\% Recall@3, yet its mask IoU is 54.79\%. This is 6.07 points below the raw spatial baseline. Figure~\ref{fig:bridge}b shows how this difference varies by reader. Changing the predictor, score projection, auxiliary supervision and organizer training together prevents a causal attribution to any one of them.

\subsection{External segmentation systems}
We evaluate RGB--text systems on the same queries and masks (Table~\ref{tab:external} and Figure~\ref{fig:external}). Florence-2~\citep{xiao2024florence2} is the strongest of the three zero-shot systems. It reaches 61.26\% overall and 69.15\% on joint queries. \rawt{} with SigLIP2 scores higher but uses supervised training on these synthetic scenes and structured query fields. CLIPSeg~\citep{luddecke2022clipseg} with its decoder adapted to the task reaches 71.16\%, 6.44 points above our best reader. Figure~\ref{fig:audit}b shows that SigLIP2 \rawt{} exceeds Florence-2 on seven of nine combinations of split and query type. Florence-2 leads on color queries in the category--color split and on pattern queries in the category--pattern split. This comparison gives context for the difficulty of the task. It cannot rank architectures under equal supervision.

\lead{A change of query with the same target.}
In Figure~\ref{fig:bed}, the lower bed is the only bed with diagonal stripes. Specifying the color \emph{yellow} leaves the correct mask unchanged. Grounding DINO with SAM~2 includes a second bed for the pattern query, then excludes it when the query includes color. Florence-2 obtains the same rounded score for both. The sofa in Figure~\ref{fig:audit} illustrates another failure. The Florence-2 output connects the striped stool to the sofa. These cases show why a single match score for an entire image would miss important errors. They do not establish how often any failure occurs.

\section{Discussion and limitations}
The two experiments point to different roles for a predicted feature. Predicting a changed view benefits from a correction that can respond to the current image. Locating a queried object benefits from keeping the patch grid and using an expected feature as a score. An extra organization step is unnecessary for the best mean mask score in this comparison. Adding guidance introduces paired training examples, a projection and a learned gain together. A control that replaces the reference with an average of unedited training objects while keeping this scoring path fixed would isolate the value of the edits.

\lead{Operational interpretability.}
An operator has an observable specification. We can request a change, render its target and measure the discrepancy. We can also compose it with a second operator and measure where the prediction fails. This identifies a behavior. It does not prove that the editable code contains only the designated attribute, that the private code has no attribute information, or that the split is unique. We did not train a single shared organizer across all 3D factors or a learned router that chooses among readers.

\lead{What should a reader retain?}
For these tasks, a useful default is to start with a spatial decoder on the frozen grid. Its improvement over the pointwise decoder exceeds the subsequent gain from guidance on both encoders. A second step is to test a predicted reference against this baseline using the same queries. That comparison revealed the largest gains for SigLIP2, particularly for joint requests. The encoders also differ in resolution, pretraining and architecture, so the result cannot be attributed to language supervision alone.

\lead{Scope of the evidence.}
The 3D scenes use six controlled factors and four specified pairs. The 2D task uses heuristic cutouts, synthetic colors, regular patterns and a finite query vocabulary. Only 309 of 5,400 generated scenes have measured nonzero overlap, so performance under heavy occlusion remains open. Single-attribute queries can match several instances more often than joint queries. Their absolute IoU difference therefore mixes specificity and difficulty. Three seeds describe run-to-run variation, with no estimate of how results change under a new cohort or a new teacher bank.

\section{Conclusion}
An attribute change can be useful in two distinct ways. It can update a feature grid so a second change can act on it, or it can provide a reference against which a reader scores each patch. The strongest evidence for the first use comes from predicting combined changes on unseen objects. For the second, the simplest successful design retains the original grid and adds a query-specific comparison. Testing both the feature prediction and the final decision exposes where an improvement in one stops carrying over to the other.

\appendix
\section{Reproduction details}
\label{app:details}
\subsection{Rendering and feature extraction}
The 3D renderer uses 32 Cycles samples per pixel, 12 camera settings per training identity and eight per validation or test identity. Each of 8,640 settings contributes 11 images. The six factors are object tint, world background color, spotlight color, horizontal and vertical translation in the camera plane, and rotation about the world $Y$ axis. A translation moves the object by $0.6\delta$ times its diameter and a rotation turns it by $0.85\delta$ radians. Signed inputs are sampled from $\{-0.45,-0.30,0.30,0.45\}$. The spotlight uses only the sign to choose a hue. The resulting 64 pair-by-input cells are nominal settings, with repeated physical values for that factor. Each object contributes eight cases per pairing on each held-out split.

DINOv2-L uses layers 6, 12, 18 and 24. We discard the class token and apply adaptive average pooling to the spatial map at each depth. We normalize each pooled token to unit length, multiply by a fixed Gaussian matrix with unit-length columns and average the four projected maps. Independent layer matrices use a common random seed (1117). The 3D bank uses a $16\times16$ lattice. For 2D, both visual encoders use a $32\times32$ lattice. DINOv2-L sees 672-pixel inputs and SigLIP2-B/16 sees 512-pixel inputs with layers 3, 6, 9 and 12. These projected grids share a shape, while each encoder has its own fitted operators.

\subsection{Training one 3D operator}
\label{app:loss}
Each factor has 6,720 single-change training pairs. A seeded split by render group assigns 5,376 to fitting and 1,344 to checkpoint selection. Four support pairs and four separate query pairs form an episode. Two four-head Transformer blocks process support summaries, followed by attention pooling with one learned query. The resulting 192-channel context is shared by all patches of an episode.

Each code encoder applies layer normalization, a linear map and a hyperbolic tangent to the same patch. The decoder uses a 192-unit hidden layer with GELU activation. Writing $v=[P_a,u_a,\delta_a]$ at one patch, the low-rank correction in Eq.~\eqref{eq:change} is
\[
 f_a=U\big((V C_a)\odot\tanh g(v)\big)+b(v).
\]
The 12 rows of $V$ limit the directions of the editable code that can influence the update. The gate $g$ and shift $b$ are two-layer networks of hidden widths 24 and 12. The nonlinear variant feeds $[C_a,v]$ to a two-layer network with a GELU hidden layer of width 64.

Let $C_0,P_0$ and $C_1,P_1$ be the codes for $H$ and $H^a$, and let $C'$ denote the predicted code. Define $d_{ij}=D_a(C_i,P_j)$ and the swap prediction $S=H+d_{10}-d_{00}$. Let $s$ be the 25th percentile of per-example mean squared change on the fitting pairs, floored at $10^{-10}$. With $m(U,V)=\MSE(U,V)$ and bars denoting spatial means, the loss is
\begin{align*}
\mathcal L={}&[m(T_a(H,\delta_a),H^a)+0.5m(S,H^a)]/s\\
&+0.125[m(d_{00},H)+m(d_{11},H^a)]\\
&+0.05m(\bar P_0,\bar P_1)+0.15m(C',C_1)\\
&+0.001[m(C_0,0)+m(C_1,0)].
\end{align*}
The swap asks whether the observed after-code can explain the change with the original private code. Reconstruction encourages the codes to retain information. The stability penalty applies to the spatial mean of $P$, leaving room for local variation. The final terms train the predicted code and regularize code magnitude.

Each of the 36 teachers trains for 1,400 AdamW steps with learning rate $3\times10^{-4}$, weight decay 0.002 and gradient norm limit 1. Every 25 steps we measure gain over addition on the internal development groups and retain the best checkpoint. The test procedure uses four fixed supports from the fitting groups per teacher. Table~\ref{tab:seeds} separates variation over test objects from variation across fits.

\begin{table}[t]
\tabcap{\label{tab:seeds}\textbf{3D progress and uncertainty.} Gain is test progress minus the seed-specific additive score, in points. Intervals resample 120 test identities with replacement 1,000 times, keeping all 32 cases per sampled identity together.}
\centering\footnotesize\setlength{\tabcolsep}{2pt}
\begin{tabular*}{\linewidth}{@{\extracolsep{\fill}}lrrrrr@{}}
\toprule
Family & Seed & Val. & Test & Gain & 95\% interval\\\midrule
Low rank &23&30.98&30.49&14.58&[14.12, 15.01]\\
&37&39.52&39.26&23.34&[22.74, 23.89]\\
&51&42.08&41.73&25.83&[25.27, 26.34]\\\midrule
Nonlinear &23&43.90&43.49&27.59&[27.02, 28.11]\\
&37&44.44&44.04&28.13&[27.59, 28.65]\\
&51&44.05&43.82&27.92&[27.40, 28.42]\\
\bottomrule
\end{tabular*}
\end{table}

\subsection{The 2D benchmark and training stages}
\lead{Scene generation.}
We extract object masks from differences between renders under controlled changes. Each of three objects per scene receives a color and pattern. We reserve one color--pattern assignment per color and separate category-specific holdouts. Training scenes and training edits exclude the reserved assignments. In an OOD scene only the designated object has the requested held-out pairing. A single-attribute query can omit part of the withheld pair. An additional 1,200 generated scenes in four other conditions are outside the reported reader evaluation.

\lead{Paired operators.}
The generation recipe gives 6,000 single-change pairs. A scene-based split reserves 574 pairs for monitoring. The paired loss scales the masked prediction error by the error of leaving the object unchanged, with a floor of $10^{-4}$. The released recipe uses 256-dimensional source and target embeddings. The update network has hidden widths 512 and 256 with GELU activations. We train for 16 epochs in batches of eight using AdamW with learning rate $3\times10^{-4}$ and weight decay 0.001. These settings follow the archived launcher defaults. During fitting, a separate auxiliary branch predicts source color and pattern. Each classification loss has weight 0.05. We clip the gradient norm at 2 and keep the checkpoint with lowest monitored error. Support selection uses the training partition, including its internal monitoring fold. No evaluation examples enter the reference table.

\lead{Main reader comparison.}
We train for four epochs with AdamW, learning rate $3\times10^{-4}$, weight decay 0.01, batch size eight and gradient norm limit 3. Seeds are 23, 37 and 51. Each epoch covers the two attribute streams for each of Tasks A and B and three for Task C. We use cross-entropy for A and B and foreground-weighted binary cross-entropy for C, with positive weights capped at 20. The optional organizer adds common-code classification, text alignment and reconstruction losses. For A and B the guided reader uses global attribute references and task-specific gains.

Table~\ref{tab:size} compares trainable parameters. The capacity control adds a two-layer residual network with hidden width 384. Each guidance module learns a $192\times192$ projection with a bias and three scalar gains. This adds $192^2+192+3=37{,}059$ parameters. Computing the frozen reference bank incurs an additional training and extraction cost.

\begin{table}[t]
\tabcap{\label{tab:size}\textbf{Parameters trained during reader fitting.} The counts exclude the frozen encoders and the separately trained operators. Both encoders feed the same width to the reader.}
\small\centering
\begin{tabular*}{\linewidth}{@{\extracolsep{\fill}}lrr@{}}
\toprule
Reader & Parameters & Change from Raw\\\midrule
Pointwise &983,323&$-1{,}771{,}520$\\
Raw &2,754,843&0\\
\rawt{} &2,791,902&$+37{,}059$\\
Capacity &2,902,875&$+148{,}032$\\
Organized &3,177,971&$+423{,}128$\\
\orgt{} &3,215,030&$+460{,}187$\\
\bottomrule
\end{tabular*}
\end{table}

\lead{Evaluation.}
For internal readers we bilinearly interpolate the logits to $672\times672$, apply a sigmoid and threshold at 0.5. For each query, IoU is the area of intersection divided by the area of union of predicted and target masks. We average per-query IoU within each split and query type, then average the nine OOD cells equally within each seed. Differences use unrounded values. Of the 2,400 OOD queries, 339 select multiple objects. All 800 joint queries select one.

\lead{Pooled-feature diagnostic.}
The separate organizer uses 96 channels each for color and pattern, 128 private channels and 128 interaction channels. It trains for five epochs. For the composition task, 2,407 training examples provide label means and fitting targets, with 593 held back for validation. The learned predictor combines projected means and label embeddings through pairwise products and a multilayer network. For predicted feature $z$ and target $t$, the loss is $d(z,t)=1-\cos(z,t)+0.25\,\MSE(z,t)$. We evaluate the full category--color--pattern prediction and two partial predictions that omit either color or pattern. All three use the same pooled target. Each partial loss has weight 0.25 and the full loss has weight 1. Fitting lasts up to 30 epochs. Transfer readers train for four epochs with frozen auxiliary components.

\lead{External adaptation.}
For CLIPSeg we train only the 1,127,009 decoder parameters with AdamW for two epochs at learning rate $10^{-4}$, weight decay 0.01 and batch size two. We use binary cross-entropy on area-resized masks and select the checkpoint by grid IoU on a held-out training fold.

\subsection{External models and visual checks}
\lead{Inputs to the reference systems.}
All systems receive the same underlying category and requested attributes for each evaluation example. CLIPSeg uses a short template such as \emph{a yellow bed with diagonal stripes pattern}. Florence-2 and Grounding DINO receive the benchmark query as text. For the two prompts in Figure~\ref{fig:bed}, the original strings were \emph{bed with diagonal stripes pattern} and \emph{bed with yellow diagonal stripes surface}. The figure uses shorter labels. The wording changes as well as the attributes supplied, so the example cannot isolate the effect of the word \emph{yellow}.

\lead{From model outputs to masks.}
Florence-2 uses the referring-expression segmentation task with one beam and a budget of 1,024 generated tokens. We rasterize the returned polygons. Grounding DINO uses detection and text thresholds of 0.25. We suppress overlapping boxes at an IoU threshold of 0.60 and keep up to 20 boxes. For each surviving box, SAM~2.1 produces several candidates. We select the mask with the highest predicted quality for that box and take the union across boxes. If no box survives, the predicted mask is empty. This rule allows multiple matches without supplying the number of target objects.

\lead{Audit examples.}
For each model we inspect six color, six pattern and six joint queries from training fold 0. Figures~\ref{fig:audit}, \ref{fig:opening} and \ref{fig:bed} show selected cases. Only the separate 3,600 evaluation queries contribute to the reported seen and OOD comparisons. The isolated-object renders illustrate the interventions. We infer no scores from those examples.

\medskip
\noindent\begin{minipage}{\linewidth}
\includegraphics[width=\linewidth]{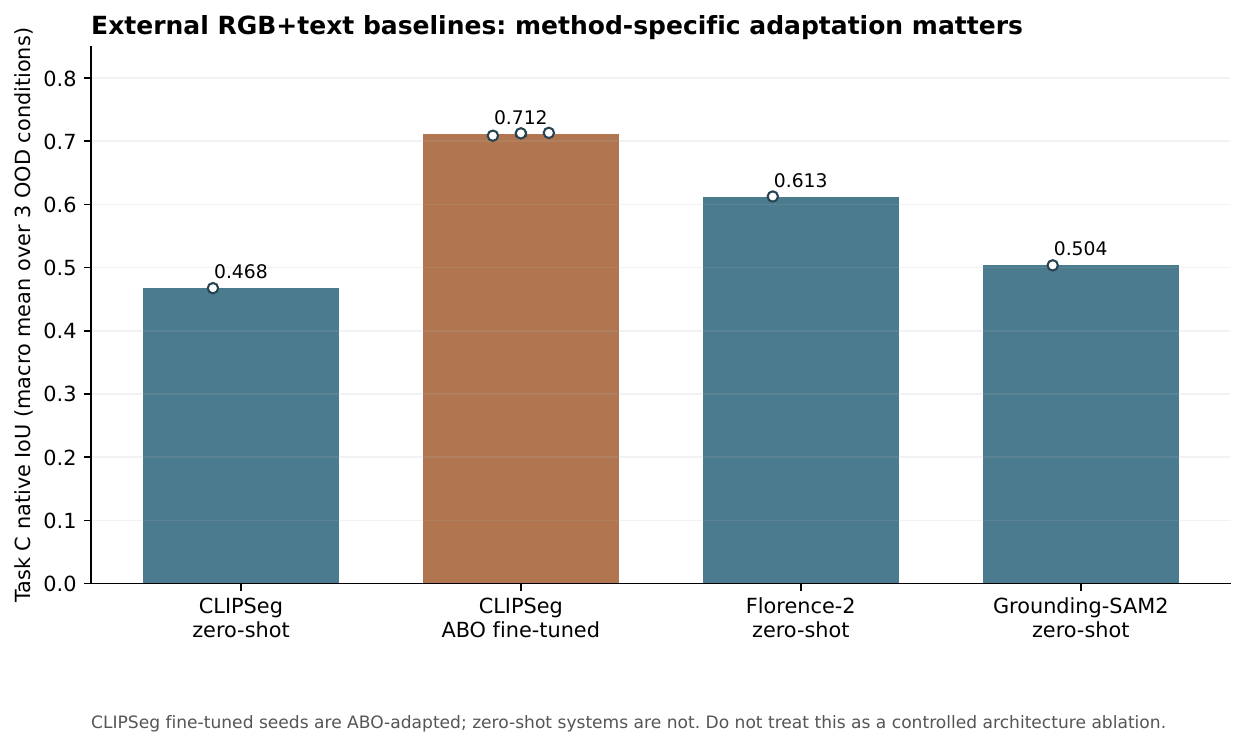}
\par\smallskip\figcap{\label{fig:external}\textbf{External RGB--text systems.} The vertical axis gives mask IoU as a fraction, averaged equally over the three OOD conditions. The second bar shows CLIPSeg after adapting its decoder. The other bars use the original pretrained models.}
\end{minipage}
\par
{\small
\section*{Data and implementation}
The \href{\coderepo}{accompanying implementation} includes the object split, rendering and scene generation recipes, feature extraction, teacher and reader training, evaluation and aggregate checks. It requires the original ABO assets and pretrained weights. Figures~\ref{fig:overview}, \ref{fig:audit}, \ref{fig:isolated}, \ref{fig:rendergrid}, \ref{fig:stability}, \ref{fig:opening} and \ref{fig:bed} use modified renders of Amazon Berkeley Objects, provided by Amazon.com under \href{https://creativecommons.org/licenses/by/4.0/}{CC BY 4.0}~\citep{collins2022abo}. Changes include compositing, recoloring, pattern application and mask overlays.

\section*{Acknowledgments}
This work was supported by the National Institutes of Health (NIH) under Award Number R01EB037669. We thank the Johns Hopkins Research IT team in \href{https://researchit.jhu.edu/}{IT@JH} for their support and for the infrastructure used in these analyses, especially \href{https://researchit.jhu.edu/research-hpc/}{DISCOVERY HPC}. Paper content is covered by patents pending.

\section*{Use of language models}
The authors used ChatGPT (OpenAI) for literature discovery, experimental planning, implementation support, debugging, visualization and editing. This assistance included identifying relevant studies, proposing ablations and validation checks, and comparing the results with published baselines. All quantitative results derive from experiments conducted by the authors. The authors retained control over the research direction, methods, protocols and scientific interpretation and take responsibility for the implementation, evidence, citations and conclusions.
\par}
\onecolumn
\section{Controlled intervention examples}
\label{app:visuals}
\noindent The training pairs show each change separately. A new render supplies the joint target. The RGB panels show the images we encode to obtain prediction targets.
\medskip

\par\noindent\begin{minipage}{\linewidth}
\centering\includegraphics[width=.51\linewidth]{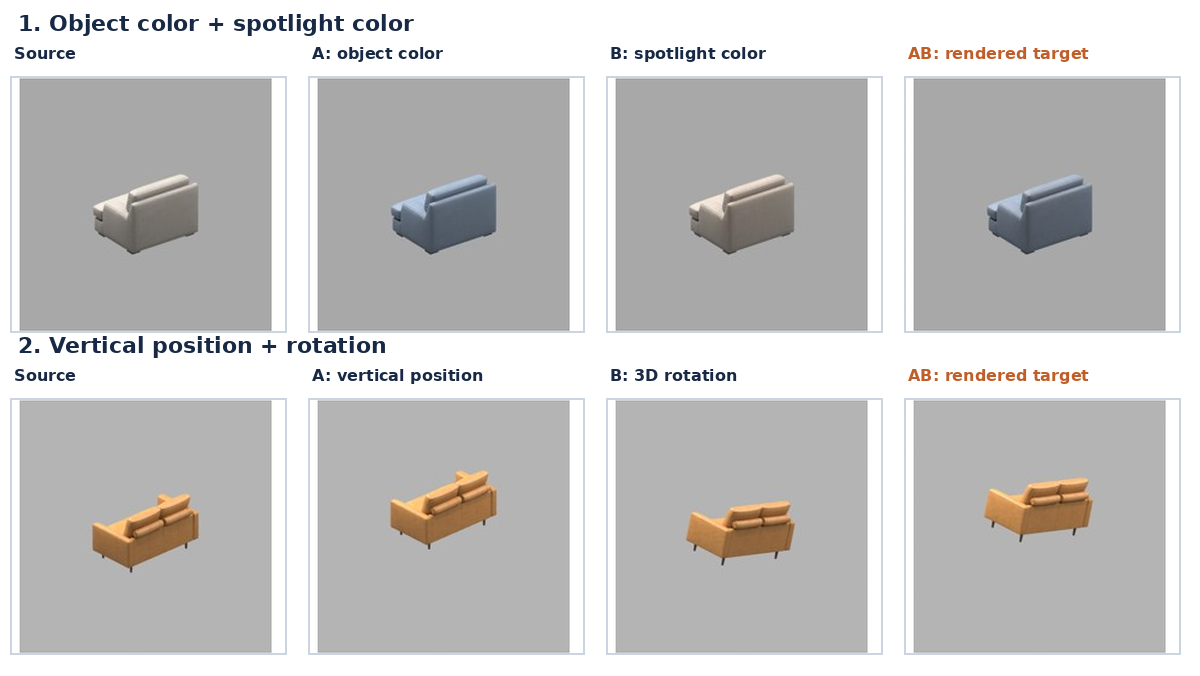}\par\vspace{4pt}
\raggedright\figcap{\label{fig:isolated}\textbf{What does the model have to predict?} A change in lighting affects the same surface as a change in tint. Moving an object changes where the effect of rotation appears. The last column shows the target for each pair.}
\end{minipage}\par
\vfill
\noindent\begin{minipage}{\linewidth}\centering
\begin{minipage}[t]{.465\linewidth}\centering
\includegraphics[width=\linewidth]{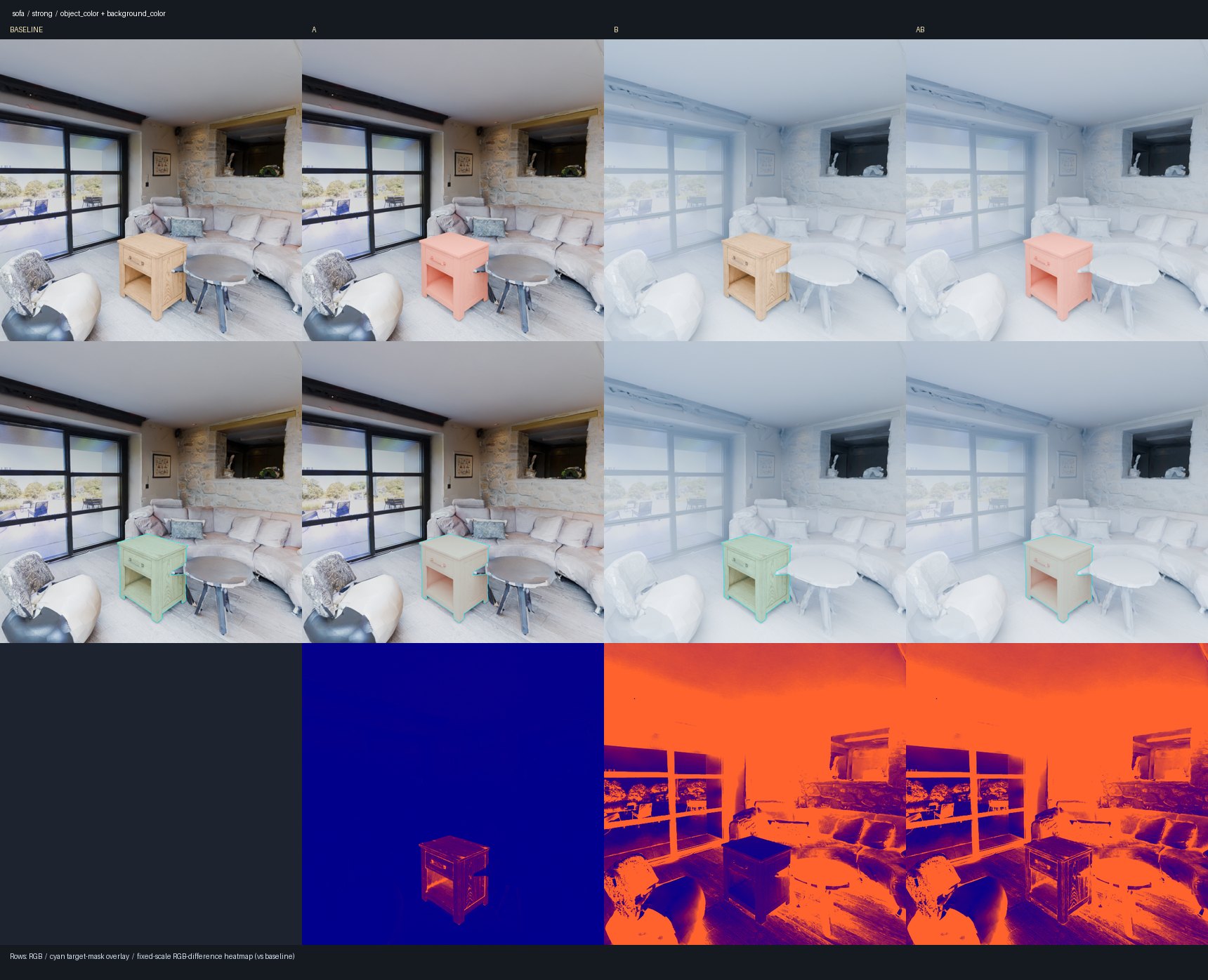}\par\vspace{2pt}
\textbf{\sffamily\footnotesize (a) Object tint and background color}\end{minipage}\hspace{.02\linewidth}
\begin{minipage}[t]{.465\linewidth}\centering
\includegraphics[width=\linewidth]{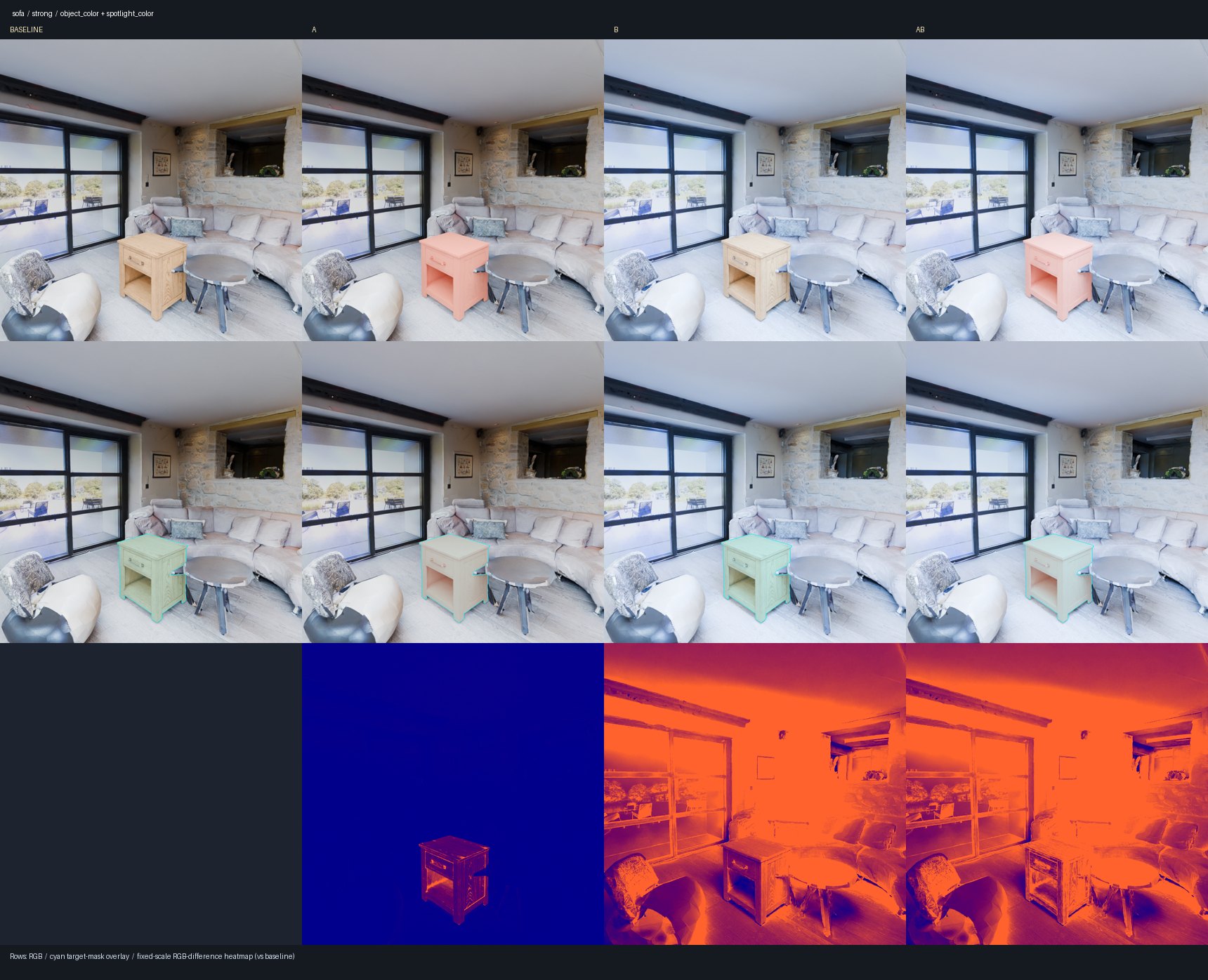}\par\vspace{2pt}
\textbf{\sffamily\footnotesize (b) Object tint and spotlight color}\end{minipage}
\par\smallskip
\begin{minipage}[t]{.465\linewidth}\centering
\includegraphics[width=\linewidth]{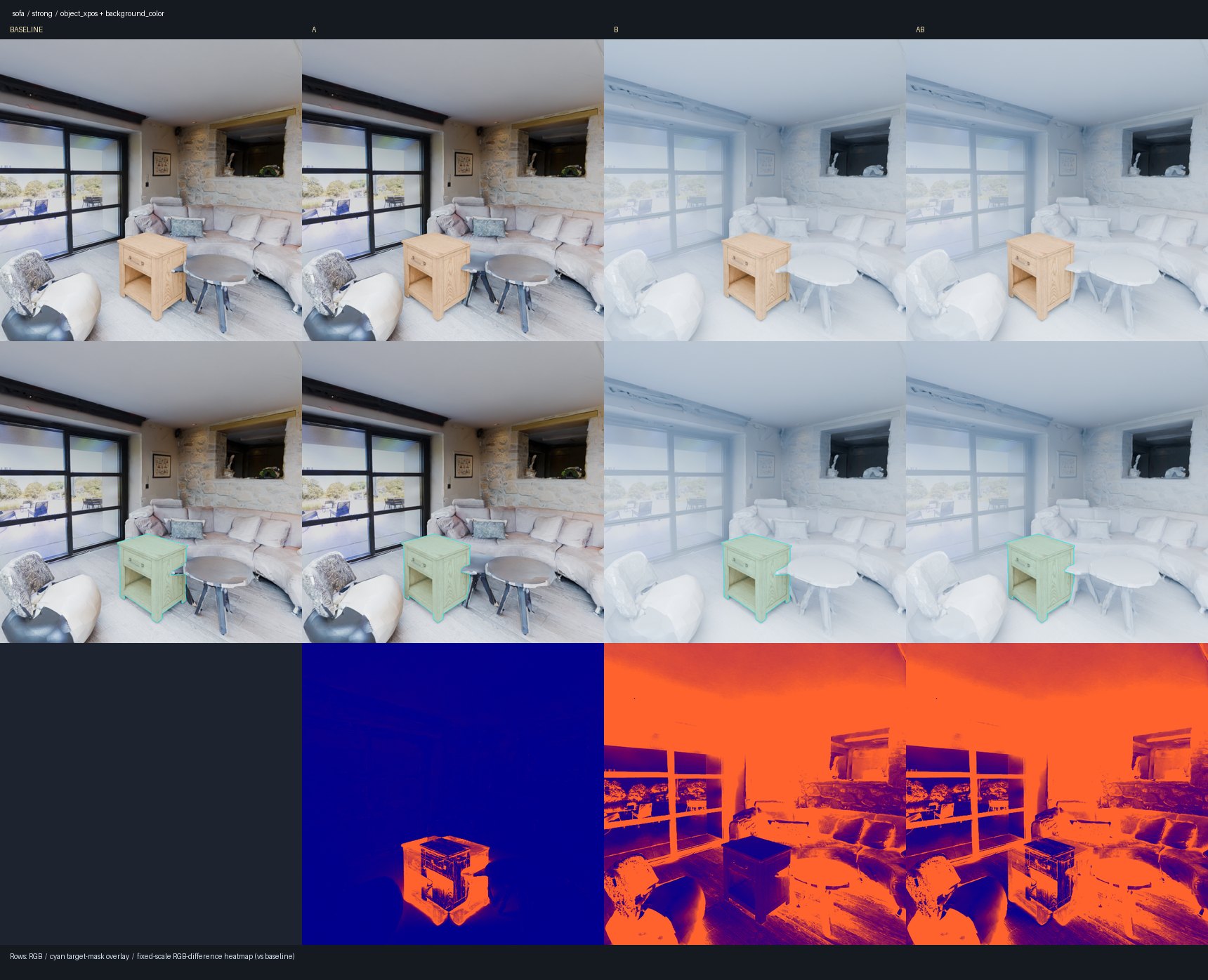}\par\vspace{2pt}
\textbf{\sffamily\footnotesize (c) Horizontal position and background color}\end{minipage}\hspace{.02\linewidth}
\begin{minipage}[t]{.465\linewidth}\centering
\includegraphics[width=\linewidth]{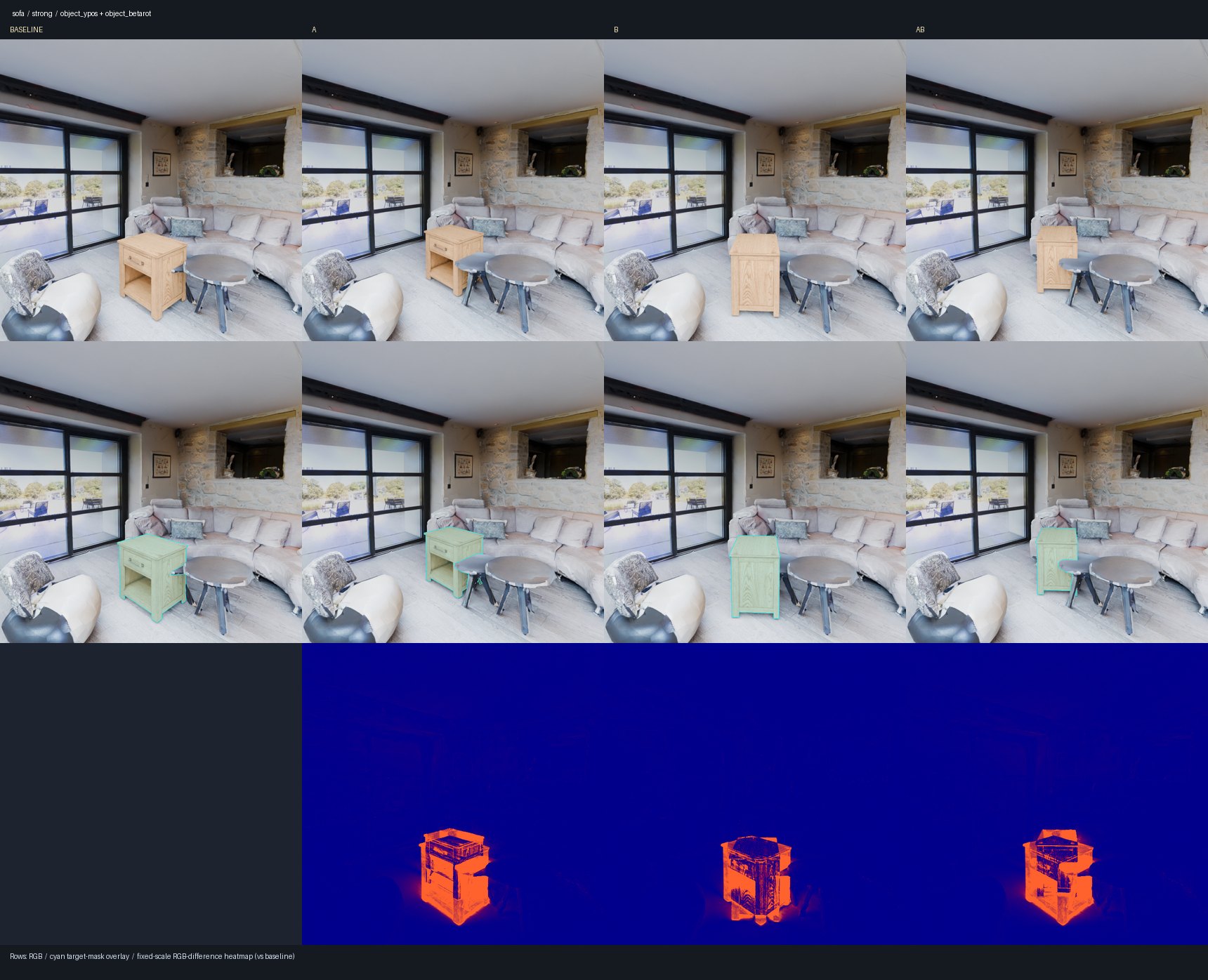}\par\vspace{2pt}
\textbf{\sffamily\footnotesize (d) Vertical position and rotation}\end{minipage}
\par\smallskip
\raggedright\figcap{\label{fig:rendergrid}\textbf{The four intervention pairs.} Each panel shows RGB renders, object masks and changes in pixel intensity. The difference maps reveal the spatial extent of each edit. We evaluate the change in feature space using Eq.~\eqref{eq:progress}.}
\end{minipage}

\clearpage
\section{How much does composition vary across runs?}
\label{app:variation}
\noindent Figure~\ref{fig:landscape} groups the test cases by edit magnitude. Here we separate three sources of variation in the reported gains. We compare training runs, inspect the four pairs separately and reverse the order of the same two operators.
\bigskip

\noindent\begin{minipage}{\linewidth}
\includegraphics[width=.492\linewidth]{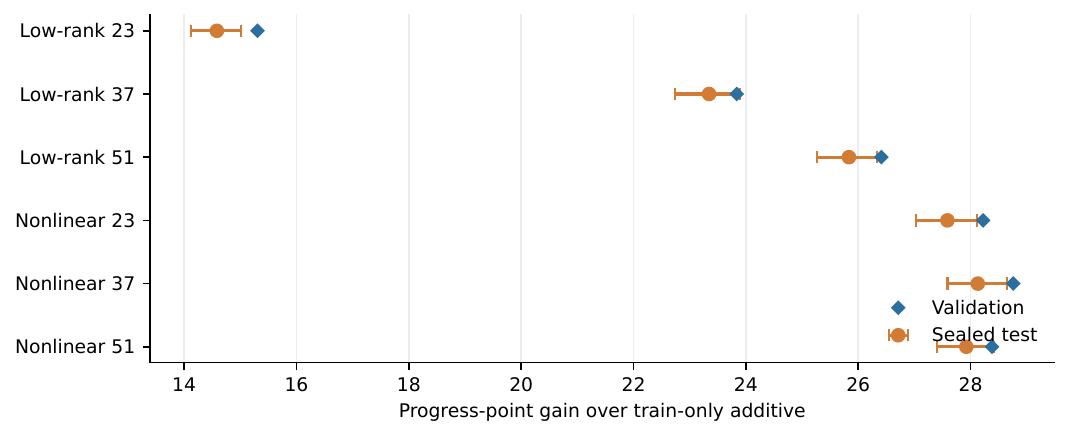}\hfill
\includegraphics[width=.492\linewidth]{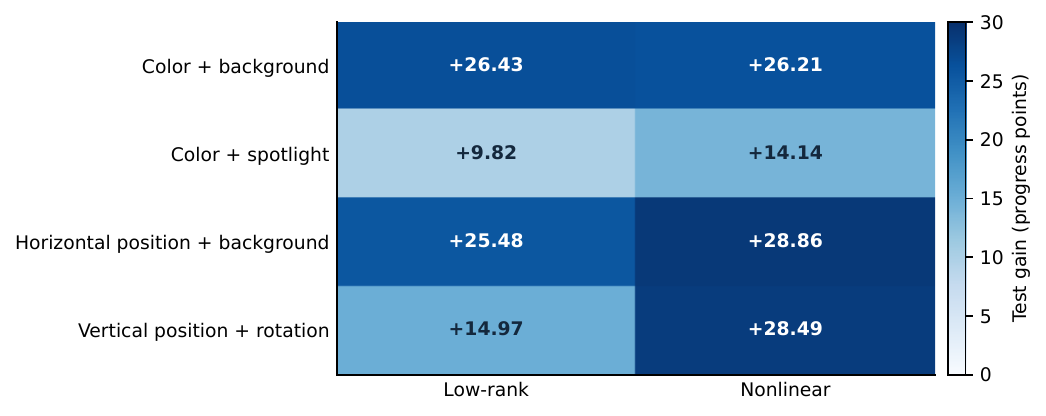}
\par\smallskip
\figcap{\label{fig:seedpair}\textbf{Gain over addition in percentage points.} Left, validation and test gains for all six fits. Test intervals resample identities within a fit, holding its parameters fixed. Right, mean test gains across the three seeds. The nonlinear operator gains 28.49 points on vertical motion and rotation, nearly twice the low-rank gain of 14.97 points.}
\end{minipage}
\vfill
\par\noindent
\begin{minipage}{\textwidth}
\noindent\begin{minipage}[t]{.475\linewidth}
\centering
\unit{Where do the edits overlap?}\par\vspace{4pt}
\setlength{\tabcolsep}{1pt}
\begin{tabular}{@{}cccc@{}}
\multicolumn{4}{@{}l}{\sffamily\footnotesize Object tint and illumination}\\[2pt]
\includegraphics[width=.232\linewidth,trim=33 385 941 109,clip]{spinter_preprint/figures/authentic_3d_two_intervention_pairs.png}&
\includegraphics[width=.232\linewidth,trim=331 385 643 109,clip]{spinter_preprint/figures/authentic_3d_two_intervention_pairs.png}&
\includegraphics[width=.232\linewidth,trim=629 385 345 109,clip]{spinter_preprint/figures/authentic_3d_two_intervention_pairs.png}&
\includegraphics[width=.232\linewidth,trim=927 385 47 109,clip]{spinter_preprint/figures/authentic_3d_two_intervention_pairs.png}\\[-2pt]
{\sffamily\scriptsize Source}&{\sffamily\scriptsize Tint}&{\sffamily\scriptsize Light}&{\sffamily\scriptsize Both}\\[5pt]
\multicolumn{4}{@{}l}{\sffamily\footnotesize Object tint and background}\\[2pt]
\includegraphics[width=.232\linewidth,trim=18 20 843 62,clip]{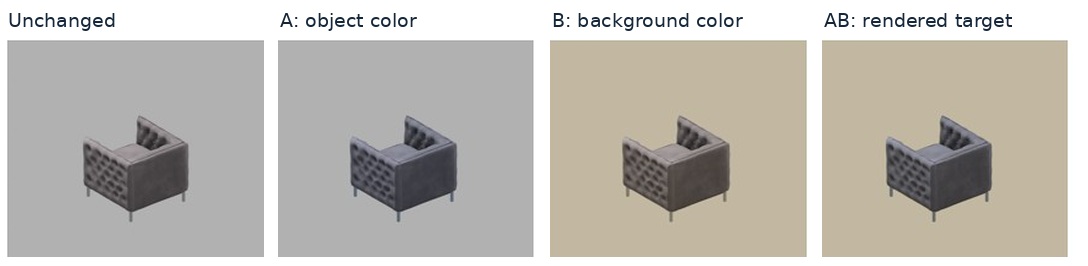}&
\includegraphics[width=.232\linewidth,trim=289 20 572 62,clip]{spinter_preprint/figures/real_3d_intervention_row.jpg}&
\includegraphics[width=.232\linewidth,trim=560 20 301 62,clip]{spinter_preprint/figures/real_3d_intervention_row.jpg}&
\includegraphics[width=.232\linewidth,trim=824 20 37 62,clip]{spinter_preprint/figures/real_3d_intervention_row.jpg}\\[-2pt]
{\sffamily\scriptsize Source}&{\sffamily\scriptsize Tint}&{\sffamily\scriptsize Background}&{\sffamily\scriptsize Both}
\end{tabular}
\end{minipage}\hfill
\begin{minipage}[t]{.50\linewidth}
\centering
\unit{Gain over addition by training seed}\par\vspace{5pt}
{\sffamily\footnotesize\textcolor{accent}{\textbf{Low rank}}\quad\textcolor{teal}{\textbf{Nonlinear}}\par}
\setlength{\unitlength}{1pt}
\begin{picture}(235,115)
\linethickness{.35pt}\color{slate}\scriptsize\sffamily
\multiput(94,13)(44,0){4}{\color{slate!25}\line(0,1){98}}
\put(94,5){\makebox(0,0){0}}
\put(138,5){\makebox(0,0){10}}
\put(182,5){\makebox(0,0){20}}
\put(226,5){\makebox(0,0){30}}
\put(88,98){\makebox(0,0)[r]{Tint + light}}
\put(88,74){\makebox(0,0)[r]{Tint + background}}
\put(88,50){\makebox(0,0)[r]{Horiz. + background}}
\put(88,26){\makebox(0,0)[r]{Vertical + rotation}}
\linethickness{.85pt}\color{accent}
\put(135.05,102){\line(1,0){4.34}}
\put(135.05,102){\circle*{3.4}}\put(137.21,102){\circle*{3.4}}\put(139.39,102){\circle*{3.4}}
\put(208.75,78){\line(1,0){4.05}}
\put(208.75,78){\circle*{3.4}}\put(209.32,78){\circle*{3.4}}\put(212.80,78){\circle*{3.4}}
\put(189.57,54){\line(1,0){29.13}}
\put(189.57,54){\circle*{3.4}}\put(210.07,54){\circle*{3.4}}\put(218.70,54){\circle*{3.4}}
\put(99.68,30){\line(1,0){100.10}}
\put(99.68,30){\circle*{3.4}}\put(180.15,30){\circle*{3.4}}\put(199.78,30){\circle*{3.4}}
\color{teal}
\put(152.61,94){\line(1,0){6.29}}
\put(152.61,94){\circle*{3.4}}\put(157.14,94){\circle*{3.4}}\put(158.90,94){\circle*{3.4}}
\put(207.61,70){\line(1,0){3.83}}
\put(207.61,70){\circle*{3.4}}\put(208.97,70){\circle*{3.4}}\put(211.44,70){\circle*{3.4}}
\put(219.40,46){\line(1,0){2.55}}
\put(219.40,46){\circle*{3.4}}\put(221.56,46){\circle*{3.4}}\put(221.95,46){\circle*{3.4}}
\put(218.78,22){\line(1,0){1.41}}
\put(218.78,22){\circle*{3.4}}\put(219.05,22){\circle*{3.4}}\put(220.19,22){\circle*{3.4}}
\end{picture}
\end{minipage}
\par\vspace{5pt}
\figcap{\label{fig:stability}\textbf{The pairing that most separates the models also has the widest spread across low-rank fits.} Left, illustrative ABO renders show how two changes can affect the same surface or different parts of the image. The last column shows the rendered target. Right, each point is one seed's gain in progress over its own additive control, in percentage points. Lines span the three fits. Overlapping points indicate similar gains.}
\end{minipage}
\par

\vfill
\par\noindent\begin{minipage}{\linewidth}
\centering\includegraphics[width=.74\linewidth]{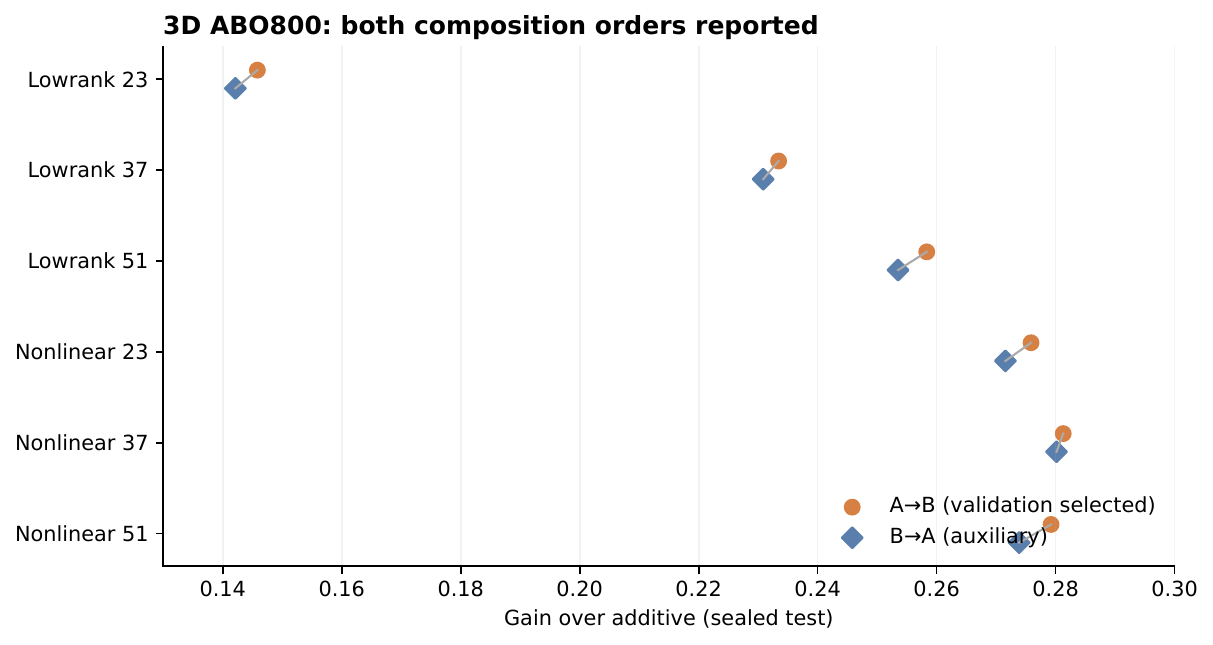}\par\vspace{4pt}
\raggedright\figcap{\label{fig:order}\textbf{The advantage over addition persists in the reverse order.} Orange marks the order selected on the validation set. Blue shows the other order on the same test objects. The horizontal scale is a fraction, so a gain of 0.20 corresponds to 20 progress points. Table~\ref{tab:seeds} gives the individual estimates for the selected order.}
\end{minipage}\par

\clearpage
\section{What changes when the reader sees a reference?}
\noindent The first comparison changes the spatial reader itself. The second holds its convolutional design fixed and varies the inputs. The last asks whether the benefit of guidance depends on what the query names and which pair the model has never seen together.
\medskip
\par\noindent\begin{minipage}{\linewidth}
\centering\includegraphics[width=.60\linewidth]{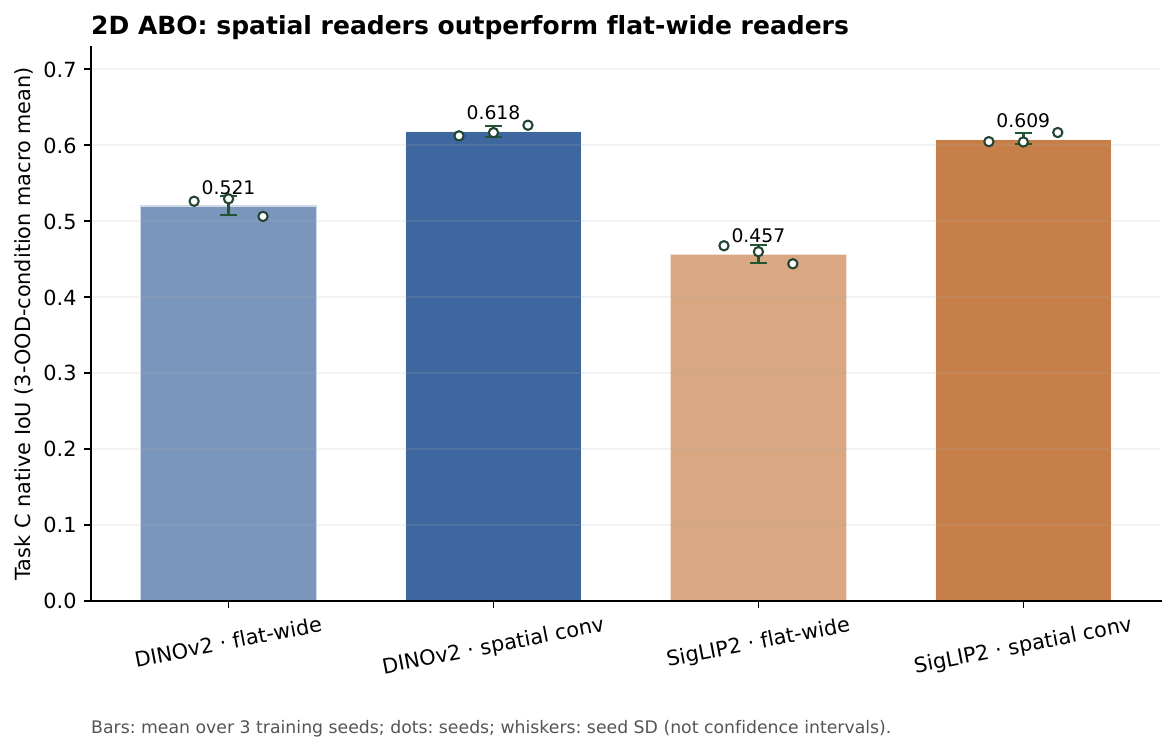}\par\vspace{4pt}
\raggedright\figcap{\label{fig:pointwise}\textbf{A spatial reader improves the OOD mean on both encoders.} Each bar averages three fits, shown by the three dots. Whiskers give the sample standard deviation across fits. The vertical scale expresses mask IoU as a fraction.}
\end{minipage}\par
\vfill
\par\noindent\begin{minipage}{\linewidth}
\centering\includegraphics[width=.96\linewidth]{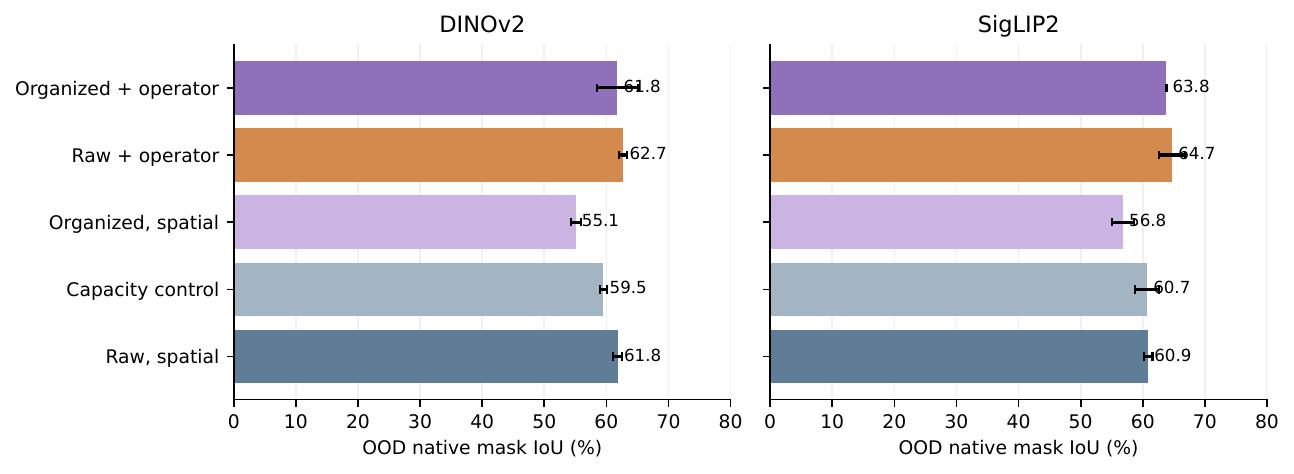}\par\vspace{4pt}
\raggedright\figcap{\label{fig:guided}\textbf{Matched spatial readers.} Bars show mean OOD mask IoU in percent. Both guided variants improve on the corresponding unguided reader. The raw reader with guidance has the highest mean on each encoder. Table~\ref{tab:readers} also reports the individual held-out pairings.}
\end{minipage}\par
\vfill
\newcommand{\gaincell}[2]{\colorbox{teal!#1}{\makebox[36pt][c]{\strut\ifnum#1>55\color{white}\fi#2}}}
\par\noindent
\begin{minipage}{\textwidth}
\centering\small
\setlength{\tabcolsep}{1.5pt}\setlength{\fboxsep}{3pt}
\begin{tabular}{@{}l@{\hspace{10pt}}ccc@{\hspace{14pt}}ccc@{}}
 &\multicolumn{3}{c}{\unit{DINOv2}}&\multicolumn{3}{c}{\unit{SigLIP2}}\\[3pt]
\textbf{Pair held out} & Color & Pattern & Joint & Color & Pattern & Joint\\[2pt]
Color--pattern & \gaincell{4}{0.16} & \gaincell{3}{0.06} & \gaincell{16}{1.03} & \gaincell{47}{3.16} & \gaincell{39}{2.63} & \gaincell{71}{4.73}\\[2pt]
Category--color & \gaincell{4}{0.13} & \gaincell{39}{2.59} & \gaincell{39}{2.61} & \gaincell{94}{6.27} & \gaincell{7}{0.46} & \gaincell{83}{5.56}\\[2pt]
Category--pattern & \gaincell{2}{0.00} & \gaincell{4}{0.12} & \gaincell{19}{1.25} & \gaincell{58}{3.86} & \gaincell{36}{2.41} & \gaincell{85}{5.66}
\end{tabular}
\par\vspace{5pt}
\raggedright
\figcap{\label{fig:queryeffects}\textbf{How much does the reference add?} Mean native mask IoU of \rawt{} minus Raw, in percentage points over three seeds. Darker cells indicate larger gains on a common scale. Each row fixes the held-out combination. Each column fixes what the query actually asks for. The bottom-left value rounds to zero.}
\end{minipage}
\par

\clearpage
\section{Can a reader find the attributes it recognizes?}
\noindent Tasks A and B supply the object regions. Task C requires the model to locate them.
\medskip
\par\noindent\begin{minipage}{\linewidth}
\centering\includegraphics[width=.60\linewidth]{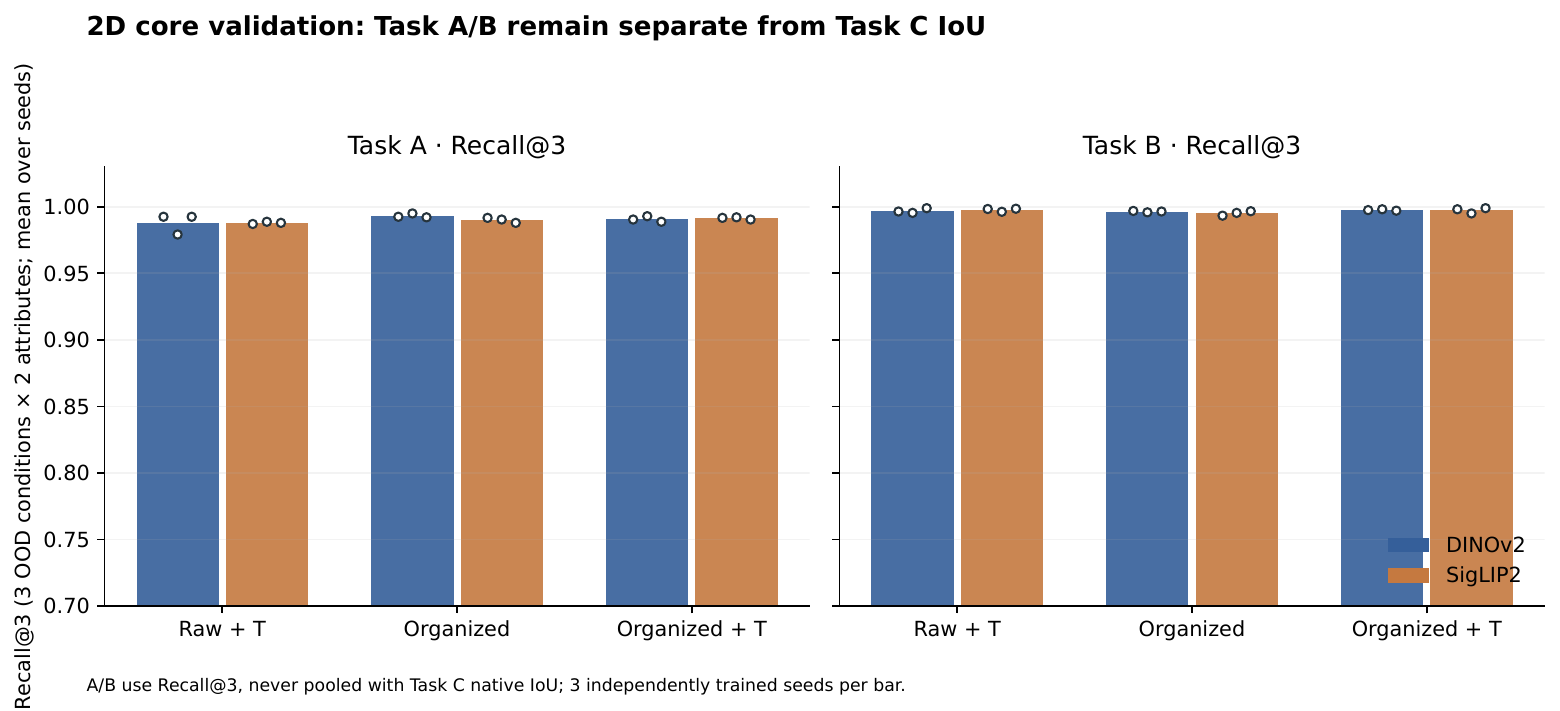}\par\vspace{4pt}
\raggedright\figcap{\label{fig:regions}\textbf{Attribute naming and matching.} Recall@3 stays near 1 for both naming (A) and matching (B). Dots show training seeds.}
\end{minipage}\par
\vfill
\par\noindent\begin{minipage}{\linewidth}
\centering\includegraphics[width=.68\linewidth]{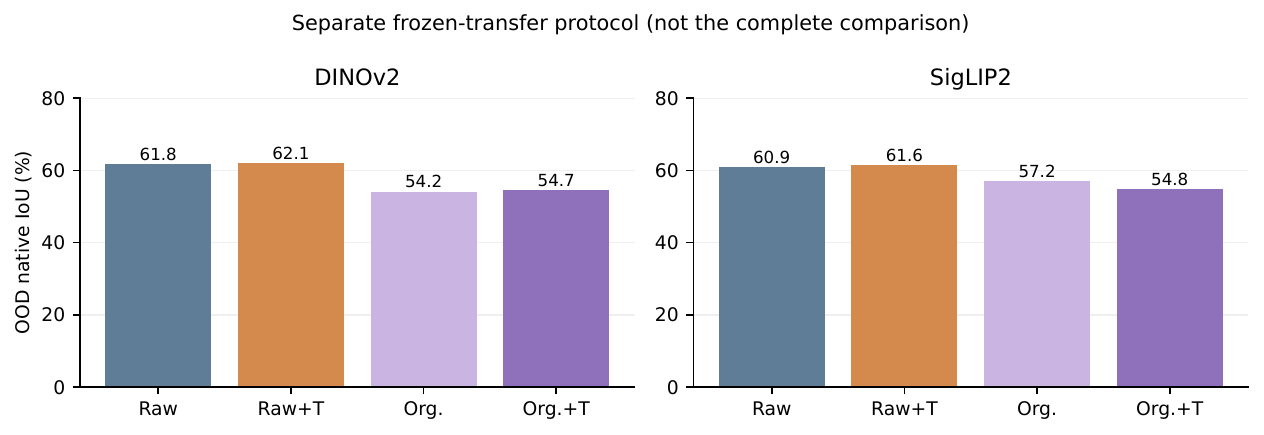}\par\vspace{4pt}
\raggedright\figcap{\label{fig:frozen}\textbf{Segmentation with a frozen predictor.} Here $+T$ uses a prediction from labels. Even with high Recall@3, mask IoU for the organized reader with guidance stays below 55\% on both encoders.}
\end{minipage}\par
\vfill
\newcommand{\posecrop}[2]{\includegraphics[width=.229\linewidth,trim=#1 24 #2 402,clip]{spinter_preprint/figures/authentic_3d_two_intervention_pairs.png}}
\noindent\begin{minipage}{\linewidth}
\noindent\textcolor{teal}{\rule{\linewidth}{.75pt}}\par\vspace{5pt}
\begin{minipage}[t]{.532\linewidth}
\centering
\unit{What if the sofa moves and rotates?}\par\vspace{4pt}
\setlength{\tabcolsep}{1pt}
\begin{tabular}{@{}cccc@{}}
\posecrop{33}{941}&\posecrop{331}{643}&\posecrop{629}{345}&\posecrop{927}{47}\\[-1pt]
{\sffamily\scriptsize Source}&{\sffamily\scriptsize Move}&{\sffamily\scriptsize Rotate}&{\sffamily\scriptsize Both}
\end{tabular}
\end{minipage}\hfill
\begin{minipage}[t]{.445\linewidth}
\centering
\unit{Which sofa has vertical stripes?}\par\vspace{4pt}
\setlength{\tabcolsep}{1pt}
\begin{tabular}{@{}ccc@{}}
\includegraphics[width=.309\linewidth,trim=0 0 1344 48,clip]{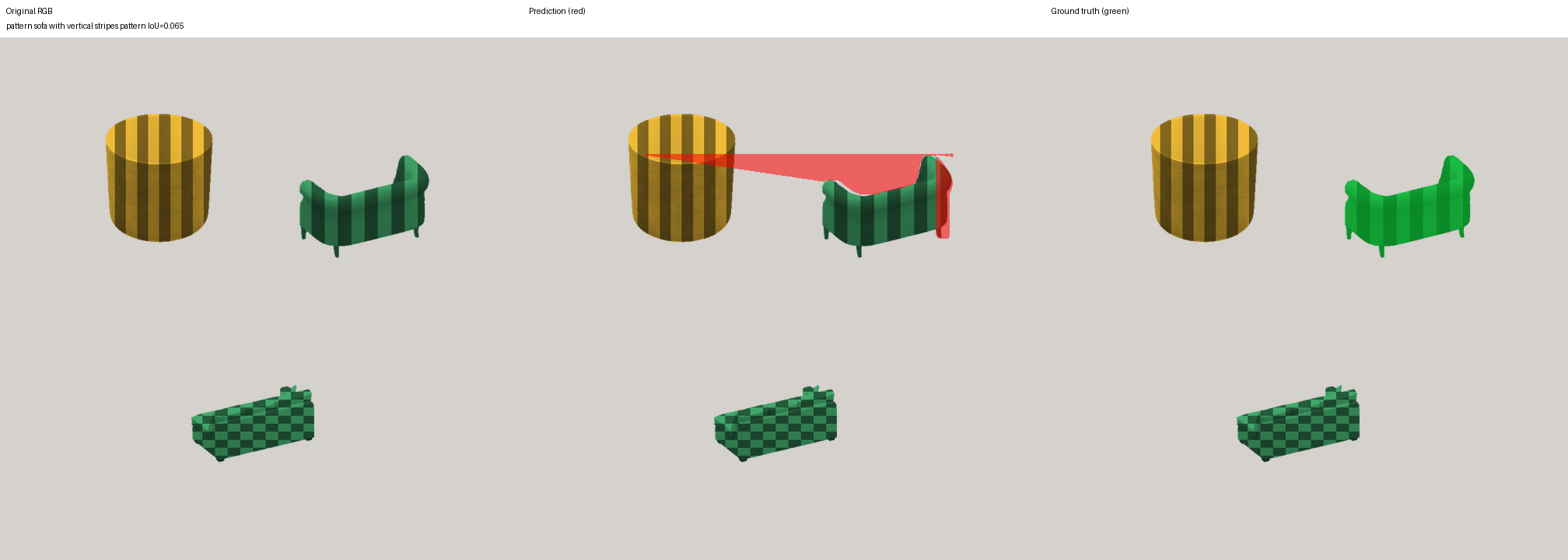}&
\includegraphics[width=.309\linewidth,trim=672 0 672 48,clip]{spinter_preprint/figures/sofa.png}&
\includegraphics[width=.309\linewidth,trim=1344 0 0 48,clip]{spinter_preprint/figures/sofa.png}\\[-1pt]
{\sffamily\scriptsize Scene}&{\sffamily\scriptsize Florence-2}&{\sffamily\scriptsize Target}
\end{tabular}
\end{minipage}
\par\vspace{5pt}
\figcap{\label{fig:opening}\textbf{Which patches belong to the object?} Left, the new pose determines where a second edit takes effect. Right, a striped stool and two green sofas make either cue alone ambiguous. Red shows the Florence-2 prediction and green shows the target in the training-fold audit.}
\end{minipage}
\par
\vfill
\par\noindent
\begin{minipage}{\textwidth}
\centering
\setlength{\tabcolsep}{1.3pt}
{\sffamily\footnotesize
\begin{tabular}{@{}cccccc@{}}
\multicolumn{2}{c}{\unit{Same scene and target}}&
\multicolumn{2}{c}{\unit{Bed with diagonal stripes}}&
\multicolumn{2}{c}{\unit{Yellow bed with diagonal stripes}}\\[4pt]
\includegraphics[width=.157\linewidth,trim=0 0 1344 48,clip]{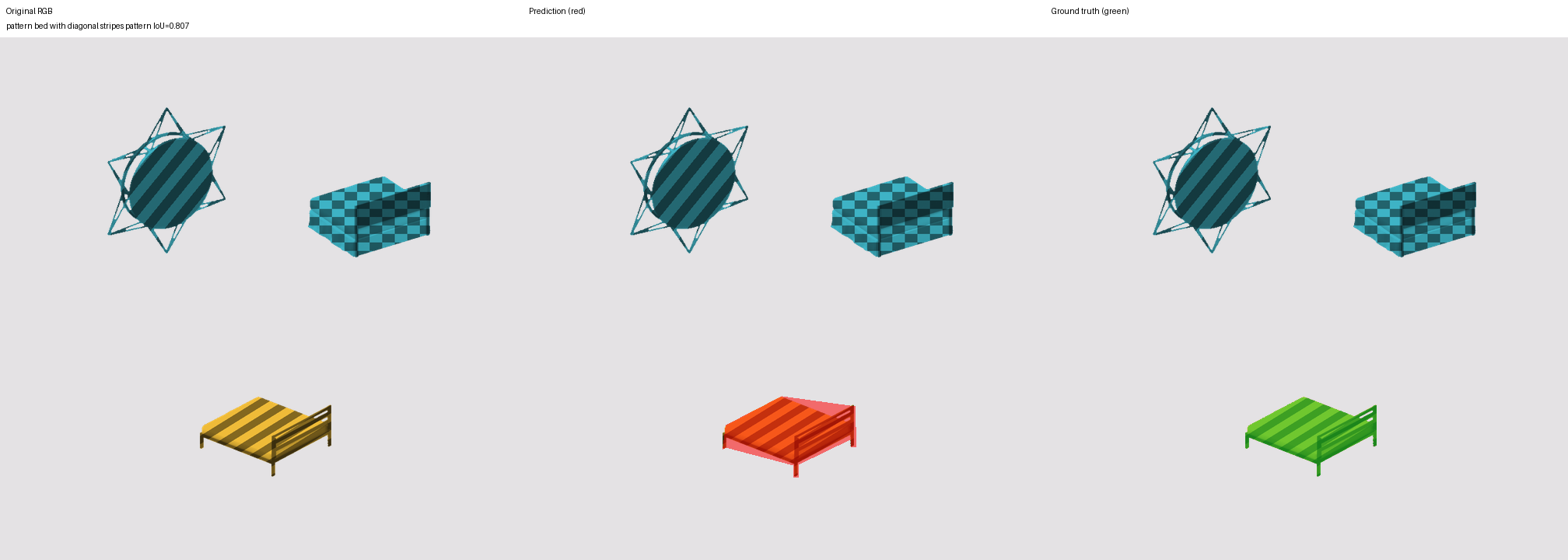}&\includegraphics[width=.157\linewidth,trim=1344 0 0 48,clip]{spinter_preprint/figures/fl6.png}&
\includegraphics[width=.157\linewidth,trim=672 0 672 48,clip]{spinter_preprint/figures/fl6.png}&\includegraphics[width=.157\linewidth,trim=672 0 672 48,clip]{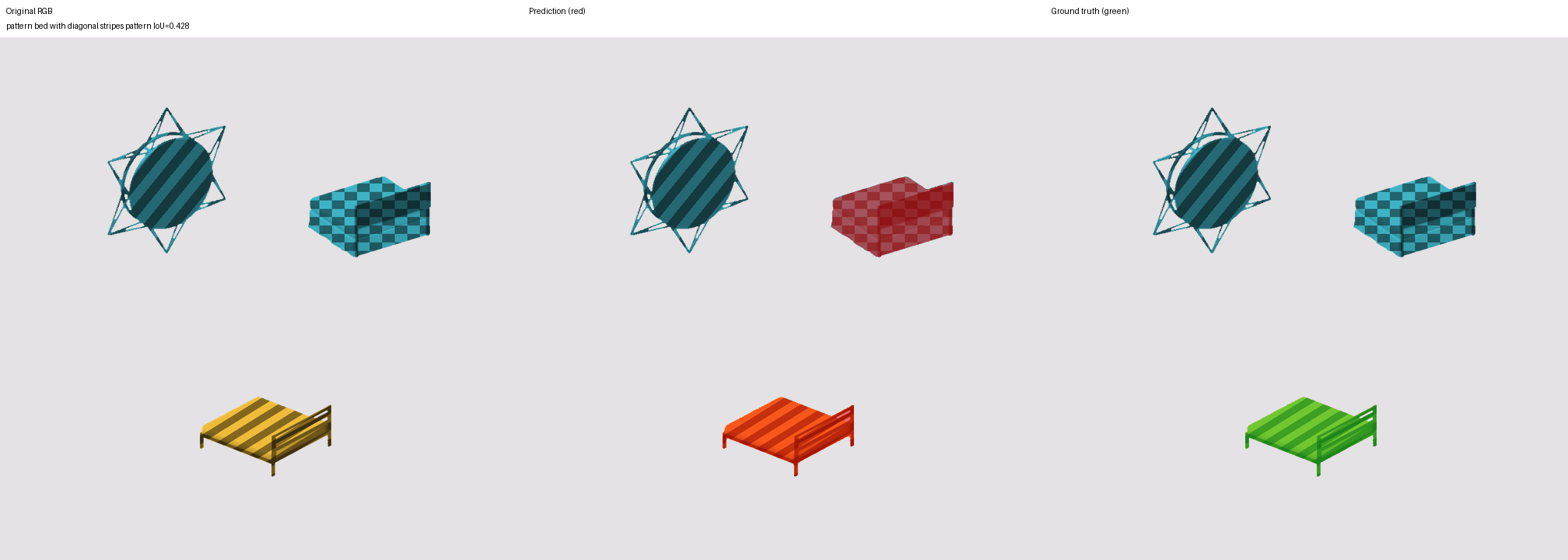}&
\includegraphics[width=.157\linewidth,trim=672 0 672 48,clip]{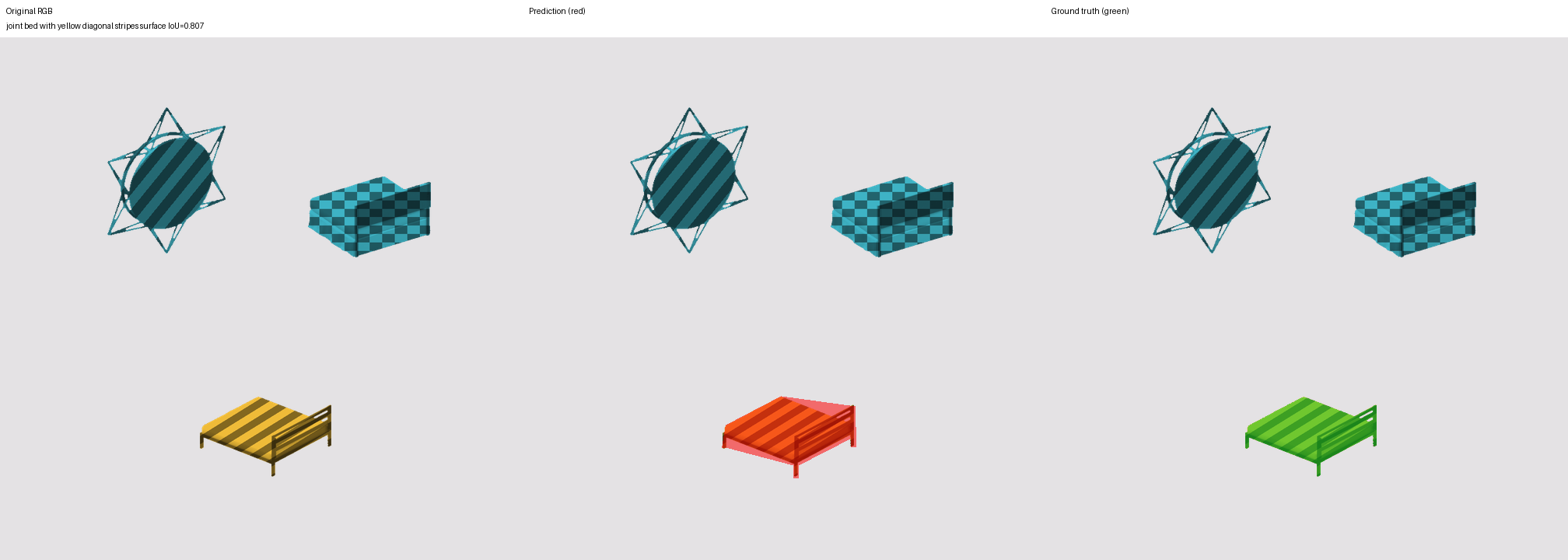}&\includegraphics[width=.157\linewidth,trim=672 0 672 48,clip]{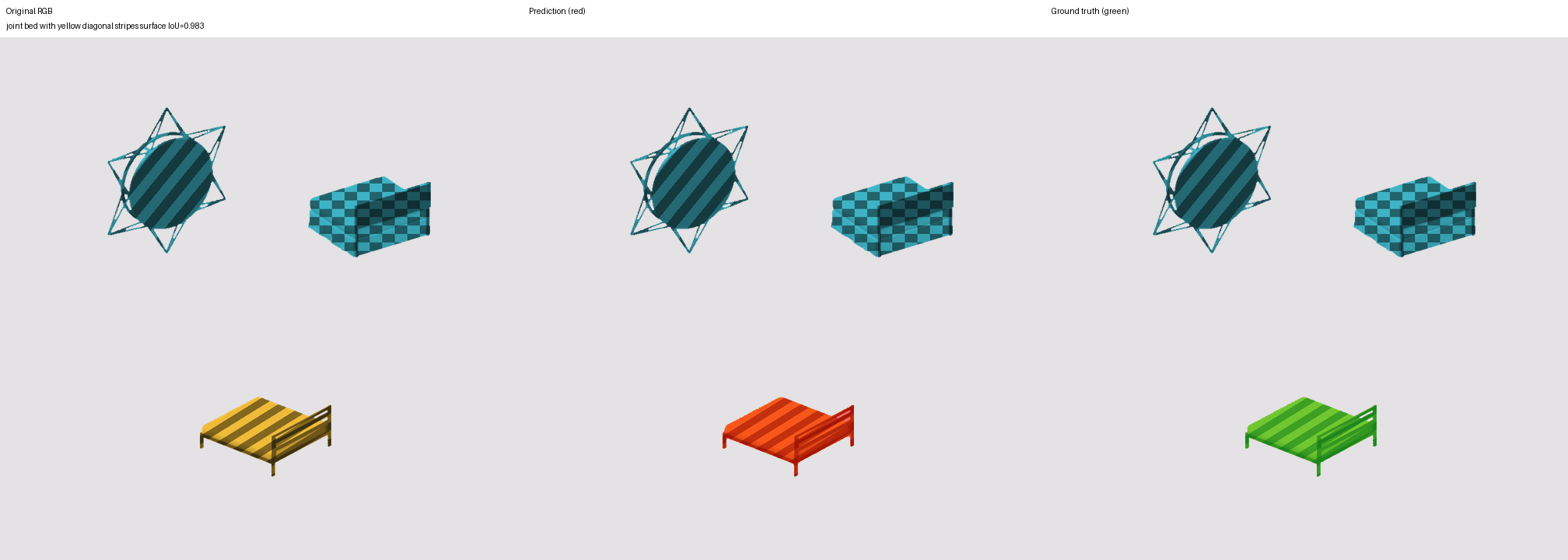}\\
Input & Target & Florence-2 & GD + SAM & Florence-2 & GD + SAM\\
&&80.7\%&42.8\%&80.7\%&\best{98.3\%}
\end{tabular}}
\par\vspace{5pt}
\raggedright\figcap{\label{fig:bed}\textbf{Adding color excludes a distractor for one model.} Red shows predicted masks. The target in green stays fixed. Scores give mask IoU for each prompt in the training-fold audit. GD + SAM denotes Grounding DINO with SAM~2.}
\end{minipage}\par

\clearpage
\begin{multicols}{2}
\raggedcolumns
{\fontsize{8}{9}\selectfont\setlength{\bibsep}{1.9pt}\bibliographystyle{spinter_preprint/preprint_ieeenat_fullname}\bibliography{spinter_preprint/preprint_refs}}
\end{multicols}
\end{document}